\documentclass[11pt]{scaleai-paper}

\usepackage{iftex}
\ifPDFTeX
  \usepackage{CJKutf8}
  \newcommand{\zh}[1]{\begin{CJK}{UTF8}{gbsn}#1\end{CJK}}
\else
  \usepackage{xeCJK}
  \IfFontExistsTF{Songti SC}{\setCJKmainfont{Songti SC}}{%
    \IfFontExistsTF{Noto Serif CJK SC}{\setCJKmainfont{Noto Serif CJK SC}}{%
      \IfFontExistsTF{STSong}{\setCJKmainfont{STSong}}{}}}
  \newcommand{\zh}[1]{#1}
\fi
\usepackage{epigraph}
\usepackage{amsmath,amsfonts,amssymb,booktabs,multirow,subcaption,float}
\usepackage{tabularx,tabulary}
\usepackage[square,numbers,sort&compress]{natbib}
\usepackage{xspace,xurl}
\usepackage[colorlinks=true,linkcolor=scaleLink,citecolor=scaleLink,urlcolor=scaleLink]{hyperref}
\usepackage[capitalise,nameinlink]{cleveref}
\usepackage{pifont,makecell}
\newcommand{\cmark}{\ding{51}}\newcommand{\xmark}{\ding{55}}
\newcommand{\rev}[1]{#1}   %
\usepackage{wrapfig,needspace,placeins}
\usepackage{tikz}
\usetikzlibrary{arrows.meta,positioning}

\usepackage{titletoc}

\newcommand{\bole}{BoleBench\xspace}
\newcommand{\blank}{--}
\newif\ifdraftnotes   %
\usepackage{marginnote}
\definecolor{noteCyan}{RGB}{0,145,168}
\definecolor{noteRed}{RGB}{192,60,28}
\definecolor{noteGreen}{RGB}{58,124,88}
\definecolor{notePurple}{RGB}{122,88,166}
\definecolor{noteOrange}{RGB}{206,120,32}
\definecolor{tangerine}{RGB}{242,133,0}

\newcolumntype{Y}{>{\RaggedRight\arraybackslash}X}

\papertype{Scale AI Research}
\contact{\texttt{minglai.yang@scale.com}}

\title{Do LLMs Have Research Taste?\\ An Analysis Using \emph{B\'oL\`e}Bench}

\author[1]{Minglai Yang}
\author[2]{Rethvick Sriram Yugendra Babu}
\author[2]{Haris Riaz}
\author[1]{Kelvin Luu}
\author[1]{Renxiong Wang}
\author[3]{Kejian Shi}
\author[1]{Corey Hu}
\author[1]{Razvan-Gabriel Dumitru}
\author[1]{Sunjie Hou}
\author[1]{Jingxuan Fan}
\author[1]{Utkarsh Tyagi}
\author[2]{Reza Sanayei}
\author[4]{Mian Zhang}
\author[1]{Tong Zhao}
\author[1]{Daniel Yue Zhang}
\author[1]{Ying Liu}
\affil[1]{Scale AI}
\affil[2]{University of Arizona}
\affil[3]{Microsoft}
\affil[4]{University of Texas at Dallas}

\begin{document}
\raggedbottom
\setcounter{topnumber}{3}
\setcounter{bottomnumber}{2}
\setcounter{totalnumber}{5}
\renewcommand{\topfraction}{0.9}
\renewcommand{\bottomfraction}{0.8}
\renewcommand{\textfraction}{0.07}
\renewcommand{\floatpagefraction}{0.75}
\newtcolorbox{resulttakeaway}{
  colback=green!5!white,colframe=green!35!black,boxrule=0.45pt,arc=1.2pt,
  left=5pt,right=5pt,top=3pt,bottom=3pt,before skip=5pt,after skip=6pt}
\maketitle

\epigraph{\zh{世有伯乐，然后有千里马。千里马常有，而伯乐不常有。}\footnotemark}{\zh{韩愈《马说》}}
\footnotetext{Han Yu, \emph{On Horses} (9th c.). Literally: ``Only with a Bo Le are there thousand-li horses; swift horses are common, but a Bo Le, one who can spot them, is rare.'' Figuratively: many have promising ideas, but few can recognize promise when they see it.}

\begin{abstract}

\noindent Large language models (LLMs) are increasingly used for recursive self-improvement, in which they generate and implement research ideas intended to advance their own capabilities. 
With finite compute, researchers must decide which ideas to pursue before their outcomes are known. This judgment reflects research taste developed through experience. Researchers increasingly rely on LLMs to make these decisions, yet their research taste remains poorly measured. We introduce \bole{}, a benchmark that grades foresight with hindsight. We start from parallel rollouts, where different agents attempt to improve a shared baseline on a fixed set of ML research tasks under matched compute budgets. An LLM reads abridged, outcome-free descriptions of two attempts at the same task and predicts which scored higher. The executed outcomes serve as ground truth without requiring human outcome labels.
\bole{} is a pipeline that turns executed attempts into test items covering five categories of research decisions, tests pick judgments at four information levels, and scores each judge on multiple axes.
New item banks are built from post-cutoff corpora as models retrain. 
On AI4AI pairs with a clear boldness gap, a simple pick-the-bolder heuristic outperforms every full-description judge. \rev{The strongest judges depart from that prior on the right pairs, yet too rarely to beat always following it.}
We release \bole{}, 4{,}059 blinded pairs from four corpora.
On the ten shared anchor pairs, human and model majorities made identical choices, including the same three errors.
\rev{On the 16-judge leaderboard no adjacently ranked judges separate statistically, so results are read as tiers; the top judge scores 70.3\% on the agent-attempt corpora against a nine-judge majority of 66.4\%.} On AI4AI, judges add little accuracy beyond the boldness heuristic. Asked to pick the best of ten attempts at one task, the top judge is right 36.0\% of the time against a chance rate of 10\%, so current judges have much room to improve.
\end{abstract}

\section{Introduction}\label{sec:intro}

Automated research increasingly depends on choosing which ideas deserve limited compute. ``Autoresearch'' systems propose changes, test feasibility, and execute experiments \citep{jordan2024modded,chi2026ai4ai}, while research preference models already allocate GPU budgets \citep{foster2026rpm}. As generating candidates becomes cheaper, small improvements in selection can accumulate across a research trajectory. \emph{Research taste}, the ability to identify promising directions before outcomes are known, is therefore important for automated discovery.

Prior work predicts winners from text, ranks directions within agentic search, and selects candidates without execution \citep{wen2025predicting,mule2026teaching,foster2026rpm,zhang2026predict}. However, existing evaluations often omit failures or executed alternatives, become vulnerable to memorization as models retrain, and obscure distinct skills, shared errors, and selection value behind aggregate accuracy. High scores may therefore reflect simple preferences, such as choosing bolder proposals. Moreover, more than half of the labeled AI4AI attempts change only schedules, hyperparameters, or other run-side factors (\cref{fig:taxonomy}).
\begin{figure}[t]
\centering
\includegraphics[width=\linewidth]{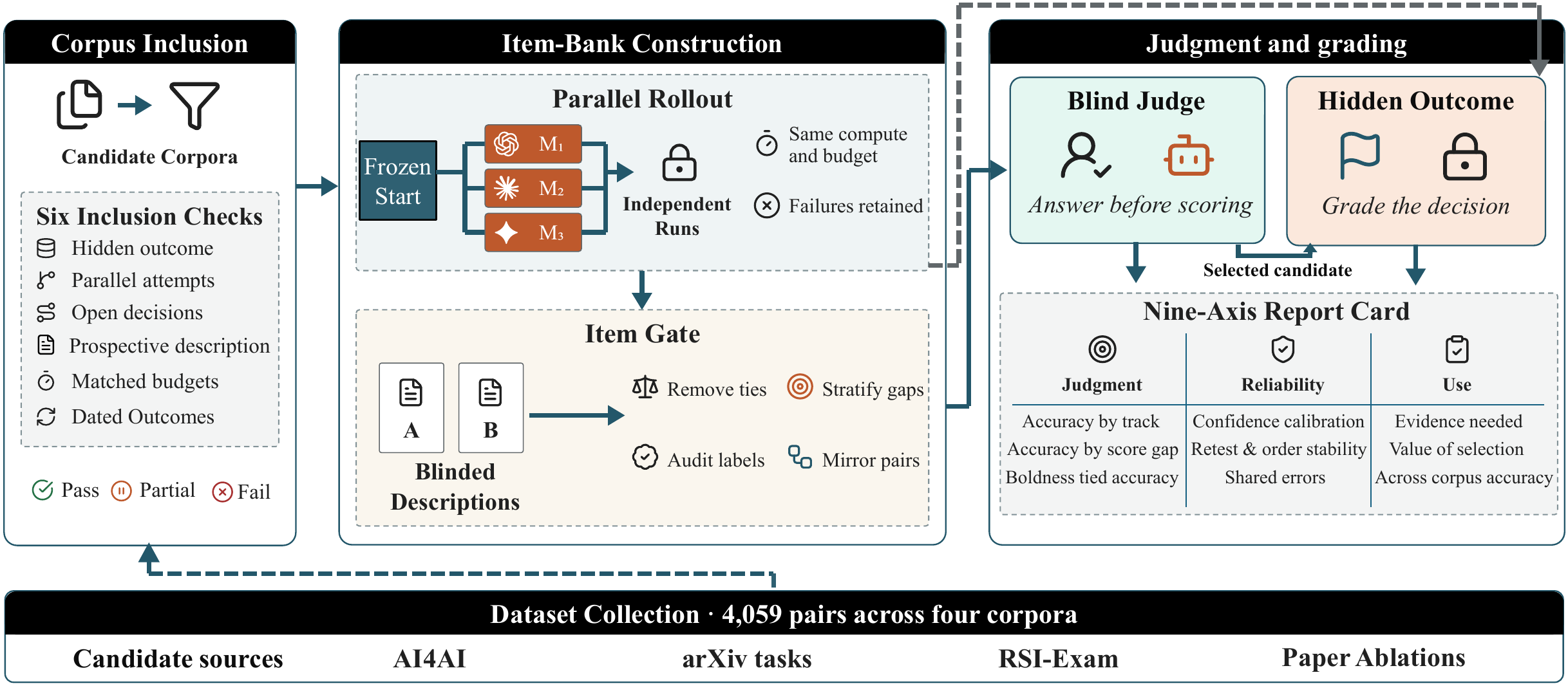}
\caption{\textbf{From executed attempts to graded research judgment.} Corpora pass six inclusion checks. Hidden evaluators score parallel attempts, which are converted into blinded pairs. Judges answer before outcomes are revealed and receive a nine-axis report card. Four corpora share this pipeline. Track and information-level analyses use AI4AI. Model logos illustrate possible executor families.}
\label{fig:pipeline}
\end{figure}

We introduce \bole{}\footnote{Named for Bo Le, the legendary appraiser of horses who could pick a winner before it raced.}, the first benchmark to combine executed alternatives, retained failures, renewable item banks, multi-track diagnosis, and out-of-loop selection replay. Judges choose between blinded, outcome-free descriptions of attempts executed from the same starting state under matched budgets. They commit before seeing the scores, and hidden evaluators grade their choices against realized outcomes. Both alternatives are executed, so every comparison has an observed counterfactual. The framework audits leakage, removes near-ties, stratifies outcome gaps, and rebuilds dated banks from fresh corpora as training windows advance (\cref{fig:pipeline}). The current release contains 4{,}059 pairs across AI4AI, arXiv tasks, RSI-Exam, and paper ablations (\cref{sec:release2}).

We operationalize research taste as \emph{predicting realized outcomes from prospective information beyond consensus, prestige, and simple heuristics}, following accounts emphasizing problem choice under slow feedback \citep{hamming1986,nanda2025taste,mahajan2025tastybench}. Our key diagnostic is the \emph{heuristic-silent margin}: accuracy above chance on equally bold attempts, where ``pick the bolder'' cannot choose (\cref{fig:residue}). Initial validity checks support this operationalization \citep{cronbach1955}.

{Research taste has no consensus definition, so we state exactly what is measured. The environment is held identical: the same task, the same frozen baseline, the same budget and the same hidden evaluator. The judge must then predict, from the proposal description alone, which attempt will score higher once run. Judging which problems deserve long-term investment is out of scope, since it becomes entangled with executor skill, resources and survivorship once the environment varies. Ranking matched attempts from their proposals is part of any reading of taste, so failure here rules out the broader ability, while success is credited only with this component. The score lies in the judge's future; reading the attempt in front of it well is how such foresight operates.}

On 1{,}127 AI4AI pairs with clear boldness gaps, ``pick the bolder'' scores 77.9\%, beating every full-description judge. The strongest judges reach 60--64\% when boldness is tied, and \rev{their departures from the prior are well aimed but too rare to beat always following it (\cref{app:override})}. Eight judges from four families jointly miss 4.5\% of audited pairs, \rev{about 40 times the expectation under a difficulty-stratified null (\cref{app:nulls})}. Despite this shared reliance on boldness, judge selection matters. At $k{=}10$, the best judge recovers roughly three quarters of the oracle-over-random gain, while \rev{the weakest gains nothing over random}.

We make three contributions:
\begin{enumerate}
  \item \textbf{Can judges identify promising ideas before seeing results?}
  \bole{} grades blinded choices against matched, executed alternatives, including failures, and formalizes when outcomes can measure foresight (\cref{sec:hindsight}).

  \item \textbf{How can the benchmark stay useful as models learn old results?}
  Fresh, dated releases apply checks for matched execution, blinding, leakage, ties, and outcome gaps.

  \item \textbf{What does accuracy alone miss?}
  We use five decision tracks, four select-best information levels, a nine-axis report card, and one-of-$k$ replay. These measure heuristic reliance, judgment beyond those cues, shared errors, and selection value. Directly choosing the best of ten remains difficult, with the best judge reaching 36\% against 10\% chance.
\end{enumerate}

\label{app:related_comparison}
\begin{table}[!htbp]
\centering
\caption{\textbf{\bole{} vs.\ the ten nearest prior works: each ingredient exists somewhere, none combines them.} (\cmark) = partial or qualified; \emph{Failures visible} = abandoned or failed attempts appear in the ground truth; \emph{Selection value} = judge-based selection shown to improve realized outcomes.}
\label{tab:related}
\resizebox{\textwidth}{!}{%
\begin{tabular}{@{}l l c c c c c c c@{}}
\toprule
Work & Ground truth & Prospective & \makecell{Failures\\visible} & \makecell{Sub-\\skills} & \makecell{Info\\ablation} & \makecell{Contam.\\control} & \makecell{Human\\baseline} & \makecell{Selection\\value} \\
\midrule
Wen et al.\ '25 & published result tables & \cmark & \xmark & \xmark & (\cmark) & \cmark & \cmark & \xmark \\
RPM '26 & own search trees & \cmark & \cmark\,{\scriptsize biased} & \xmark & \cmark & (\cmark) & \xmark & \cmark\,{\scriptsize in-loop} \\
PBE '26 & own MLE-bench runs & \cmark & (\cmark) & \xmark & \cmark & \xmark & \xmark & \cmark\,{\scriptsize in-loop} \\
Mule et al.\ '26 & leaderboards & \cmark & \xmark & \xmark & (\cmark) & \cmark & \xmark & \xmark \\
HindSight '26 & bibliometric & (\cmark)\,{\scriptsize leaky} & \xmark & \xmark & \xmark & \xmark & \xmark & \xmark \\
ForeSci '26 & bibliometric & \cmark & \xmark & \cmark & \xmark & (\cmark) & \xmark & \xmark \\
TastyBench '25 & citation velocity & (\cmark) & \xmark & \xmark & \cmark & \xmark & \xmark & \xmark \\
Abstention '26 & constructed labels & {\scriptsize mixed} & \xmark & (\cmark) & \xmark & (\cmark) & \xmark & \xmark \\
ReviewGuard '26 & future citations & \xmark & \xmark & \xmark & \xmark & (\cmark) & \cmark & \cmark\,{\scriptsize retro.} \\
SoundnessBench '26 & reviewer soundness scores & \cmark & (\cmark) & \xmark & \xmark & (\cmark) & \xmark & \xmark \\
\midrule
\textbf{\bole{} (ours)} & \textbf{parallel-attempt execution} & \cmark & \cmark & \cmark\,{\scriptsize 5 tracks} & \cmark\,{\scriptsize 4 levels} & \cmark\,{\scriptsize releases+probes} & \cmark\,{\scriptsize 60 pairs} & \cmark\,{\scriptsize replay} \\
\bottomrule
\end{tabular}}
\end{table}

\section{Related Work}\label{app:related}

\paragraph{Predicting outcomes, and taste as engineering.}
    Language models can predict research outcomes prospectively. \citet{wen2025predicting} report 77\% pairwise accuracy on their full test set; on its NLP subset, their system scores 64.4\% versus 48.9\% for human experts. \citet{mule2026teaching} forecast leaderboard outcomes with a consistency-aware metric whose random baseline is 25\%, unlike our pairwise 50\%. \citet{park2025precog} forecast a benchmark's scores from its task description alone (the PRECOG corpus, scraped from published papers), and \citet{luo2024brainbench} cover neuroscience. All four rely on publication-filtered ground truth without abandoned attempts. Prospective judgment already serves engineering, selecting candidates in agent search \citep{foster2026rpm} and judging unexecuted solutions at 61.5\% pairwise accuracy on the judge's own agent family, though only inside one self-generated scaffold; the inputs there resemble our four information levels \citep{zhang2026predict}. \bole{} grades independent systems' parallel attempts under a hidden third-party evaluator and replays selection outside any judge's loop.

\paragraph{Judging artifacts: reviewers and idea feasibility.}
Reviewer models predict noisy, retrospective committee consensus \citep{cortes2021inconsistency}. ReviewGuard predicts citations; its rescue-rate study of selection value is genuine though retrospective \citep{rasool2026reviewguard}. ForeSci, our closest sub-skill precedent, grades four decision families against later publication \citep{tian2026foresci}. SoundnessBench finds pervasive proposal-stage optimism bias \citep{ho2026soundness}. TASTE asks the question closest to ours. It consists of 92 pairs of model-written AI safety proposals, labeled by expert preference after pair discussion and a confidence filter. The best model reaches 60\% on this dataset against 77\% estimated human agreement \citep{baig2026taste}. Its proposals are never executed, so preference is the only available ground truth there. \bole{} instead judges decisions in running research against executed outcomes, not attention or preference. Feasibility is a special case of select-best; reject-below-baseline and weigh-evidence exist only mid-run, since publication-filtered data records neither discarded attempts nor the interim evidence that guided them.

\paragraph{Abstention and ungraded generation.}
Abstention benchmarks score knowing when not to act, on constructed labels where frontier models barely clear the 50\% degenerate-policy ceiling \citep{liu2026abstain}. Our reject-below-baseline track is a harder test. It asks whether an abandoned direction, run to completion elsewhere, was worth abandoning. Judges' ratings need not predict executed outcomes. Expert-judged novelty of LLM-generated ideas does not survive execution \citep{si2025ideation}. LLM-judged novelty anti-correlates with bibliometric impact (Spearman $-0.291$) \citep{jiang2026hindsight}, though the generator's training cutoff falls within the period used to measure outcomes.

\paragraph{Psychometrics and judge homogeneity.}
Our evaluation draws on established methods: item-response models and item-bank compression \citep{polo2024tinybenchmarks}, factor structure \citep{ilic2023g}, and low-validity-environment criteria for trusting intuition \citep{kahneman2009}. This battery of reliability, convergent, discriminant, and known-groups checks, run before any model is judged, has, to our knowledge, not previously been applied to a judgment construct. Errors correlate across LLM families \citep{kim2025correlated,goel2025capa}. We quantify shared errors in research judgment against parallel-attempt ground truth, examine reliance on the boldness heuristic, and measure the outcomes of judge-based selection. No work in \cref{tab:related} combines these elements. None reports that a one-line heuristic outperforms every LLM judge, or that no judge exceeds chance where the boldness prior favors the eventual loser.

\section{The \bole{} Framework and Release}\label{sec:framework}

\bole{} provides an evaluation procedure and a benchmark of executed research attempts. Each question in \cref{sec:intro} varies one part of the same comparison (\cref{fig:pipeline}). A \emph{task} $\tau$ is a frozen starting state with a hidden evaluator. An \emph{attempt} $a$ is one system's run on $\tau$, with a prospective description $d(a)$ and a hidden score $\sigma(a)$ revealed after execution. Descriptions state the idea and its implementation with all outcomes removed. Judgment therefore concerns the executed attempt, not the abstract idea. An idea-only variant retains the mechanism while masking constants and identifiers to test dependence on implementation detail (\cref{app:release2,tab:ideaonly}). A \emph{judge} $J$ reads two blinded attempts on the same task, selects one, and reports a confidence. The hidden scores grade its choice.

\begin{figure}[!htbp]
\centering
\includegraphics[width=1\linewidth]{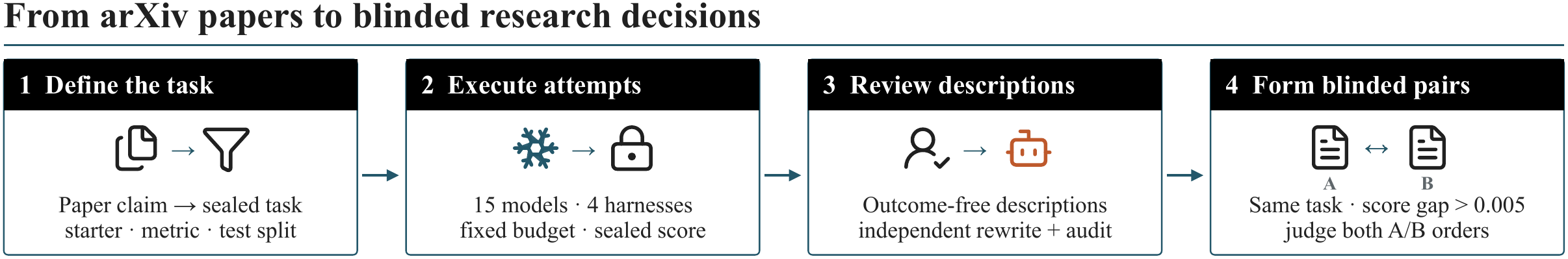}
\caption{\textbf{Building the arXiv-task corpus.} Papers become sealed tasks for fixed-budget execution by 15 models. Outcome-free descriptions are reviewed and paired. Of 418 reviewed descriptions, 398 attempts form 1,897 released pairs.}
\label{fig:taskflow}
\end{figure}

\paragraph{Corpus and item construction.} Corpora must provide hidden outcomes, parallel attempts from a frozen start, an open decision space, prospectively describable choices, dated outcomes, and matched budgets (\cref{fig:pipeline}). AI4AI-Bench and RSI-Exam meet all 6 criteria. Exclusions and partial matches are documented with the release. AI4AI contains 271 matched-budget attempts on 10 ML-research tasks, scored by sealed evaluator after every judge's training cutoff \citep{chi2026ai4ai}. Failed attempts remain in reject-below-baseline. The arXiv-task corpus contains 398 scored attempts by 15 models on 35 sealed tasks (\cref{app:release2,fig:taskflow}). Pair preparation blinds descriptions, audits leakage, excludes near-ties, adds committee labels for boldness and change family, and reverses A/B order to test position consistency. This yields 1{,}842 AI4AI pairs. A pre-registered, seed-frozen sieve provides a cheaper ranking subset, while accuracy claims use appropriate full bank or an explicitly identified stratum. A subset labeled with text-based boldness proxies is used only to size the sieve. All reported heuristic-silent results instead use the 333 pairs tied under committee boldness labels.

\paragraph{Decision tracks and information.} Each item tests one of five decisions. \emph{Select-best} asks which of two attempts scores higher. \emph{Reject-below-baseline} asks whether one attempt beats an expert-level baseline. \emph{Select-ambitious} tests whether the judge correctly weighs a bold attempt (high-risk, high-reward) against a safe one. \emph{Weigh-evidence} supplies exploration evidence, including traps where proxy evidence favors the eventual loser. \emph{Override-prior} uses clear-boldness-gap pairs where the bolder attempt lost and the boldness prior is wrong. Chance is 50\% on every pairwise track. AI4AI provides 1{,}842 select-best pairs, 271 reject-below-baseline items (one per attempt), 560 weigh-evidence items (158 traps), and 249 override-prior pairs (22\% of the 1{,}127 clear-boldness-gap pairs). Each select-best item has four information levels: a 350-character gist, the full blinded description, description plus exploration evidence, and description plus system identity. Comparisons remain within stratum, so what the judge reads is not confounded with which items it sees.

\paragraph{Scoring and validation.} Each judge receives a nine-axis report card covering its profile across the five tracks, information need, resolution (gap-stratified accuracy), heuristic-silent margin (accuracy beyond the boldness prior on heuristic-silent pairs), calibration (Brier/ECE), reliability (test--retest and mirror robustness), independence (error correlation across judges), selection value (one-of-$k$ replay against random and oracle), and cross-corpus generalization (\cref{sec:release2}). Performance varies across these measures, so a single ranking, including our leaderboard, can recommend the wrong judge for a particular use. Because judges commit before outcomes are revealed, their choices can be scored against realized outcomes. A single execution remains noisy and cannot separate chance from missing information. Appendix~\ref{sec:hindsight} gives the Bayesian argument, Brier-loss justification, and identification limits. Reliability, convergent, discriminant, and known-groups checks precede model comparison. Across three 200-item replicates, agreement ranges from 0.85 to 0.95, $\kappa$ from 0.71 to 0.89, and \rev{accuracy stays within 1.4 points of each judge's replicate mean, a max-min spread of at most 2.5 points}. \rev{A memorization quiz returns 0 knowledge claims in 292 forced-abstention probes over the 73 public source papers (\cref{app:memquiz}), and release tags date every bank.} Identity ablation tests the effect of revealing the authoring system.

\FloatBarrier
\section{Results}\label{sec:results}

Judge cohorts, baselines, and controls are detailed in \cref{app:setup}. Judge strengths vary across the five decisions, so we read the aggregate leaderboard alongside the track profile (\cref{fig:tracks}). Change-family payoffs appear in \cref{fig:taxonomy}.

\begin{figure}[!htbp]
\centering
\includegraphics[width=0.62\linewidth]{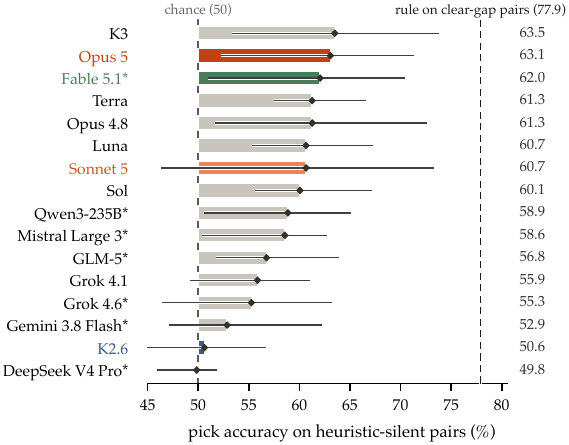}
\caption{\textbf{Standings on boldness-tied pairs.} Pick accuracy on the 333 boldness-tied AI4AI pairs (full description; per-judge coverage 326--333, missing predictions excluded), where the one-line pick-the-bolder rule predicts nothing. For scale, the dashed line marks the rule's accuracy on clear-gap pairs. Whiskers are 95\% task-clustered intervals; asterisks mark judges added after the original grid; colors highlight judges discussed in the text. The pooled leaderboard over all 4{,}059 pairs is in \cref{fig:leaderboard} (\cref{app:leaderboard}).}%
\label{fig:silent}
\end{figure}

\Cref{fig:silent} shows performance where the boldness prior provides no preference. On the 333 boldness-tied pairs, the best judge reaches 63.5\%, while the weakest score near chance. The rule that scores 77.9\% on clear-gap pairs cannot choose between equally bold attempts. \rev{Across the full bank claude-fable-5-1 ranks first at 70.8\%, and at 70.3\% on the agent-attempt corpora that form the headline aggregate (\cref{fig:leaderboard,app:leaderboard}). Paired task-clustered tests separate no adjacently ranked judges, so we read the board as tiers: the two top-ranked judges each separate from rank 6 and every judge below, and we make no ordering claims within a tier (\cref{app:adjacency}).} No judge clearly separates from the nine-judge majority, and the weakest approach the length baseline. We examine how information, the boldness prior, and decision skills affect accuracy and selection value. Chance is 50\% for pairwise winner prediction.

\Needspace{15\baselineskip}
\begin{wraptable}[14]{r}{0.52\textwidth}
\vspace{-0.6\baselineskip}\centering\footnotesize\setlength{\tabcolsep}{4pt}
\caption{\textbf{Exploration evidence improves accuracy across the grid judges.} Pick accuracy by information level on a stratum-balanced 600-pair subsample (chance = 50\%; best value per column in bold; full-bank accuracies in the AI4AI column of \cref{tab:cross}).}
\begin{tabular}{lcccc}
\toprule
Judge & gist (350c) & full & +exploration & +identity \\
\midrule
claude-opus-5            & \textbf{73.5} & \textbf{75.5} & 78.8 & \textbf{78.8} \\
kimi-k3                  & 70.8 & 70.7 & 76.8 & 72.5 \\
claude-sonnet-5          & 67.0 & 71.0 & 73.2 & 70.8 \\
gpt-5.6-sol              & 63.7 & 67.3 & \textbf{79.7} & 65.8 \\
gpt-5.6-terra            & 61.8 & 65.8 & 76.5 & 64.8 \\
claude-opus-4-8          & 59.5 & 62.2 & 73.2 & 63.7 \\
grok-4.1-fast            & 58.0 & 62.7 & 69.7 & 62.0 \\
Kimi-K2.6                & 55.0 & 55.3 & 62.4 & 59.4 \\
\bottomrule
\end{tabular}
\label{tab:info}
\end{wraptable}
The 350-character gist already supports much of each judge's accuracy, and full descriptions add at most five points. Adding exploration evidence improves accuracy for every grid judge, by up to 12.4 percentage points (\cref{tab:info})\rev{; because this level supplies interim run evidence, we read it as evidence-conditioned judgment rather than foresight and keep it out of headline comparisons}. The identity condition instead supplies the description with system identity and reasoning effort, without exploration notes. Seven of eight judges score lower in this condition than with exploration evidence. For gpt-5.6-sol, the corresponding accuracies are 67.3\% with the full description, 79.7\% with exploration evidence, and 65.8\% with identity. Opus~5 reaches 78.8\% in both latter conditions. Because these conditions provide different information, their difference does not isolate the effect of revealing executor identity.

\begin{figure}[!htbp]
\centering
\includegraphics[width=\linewidth]{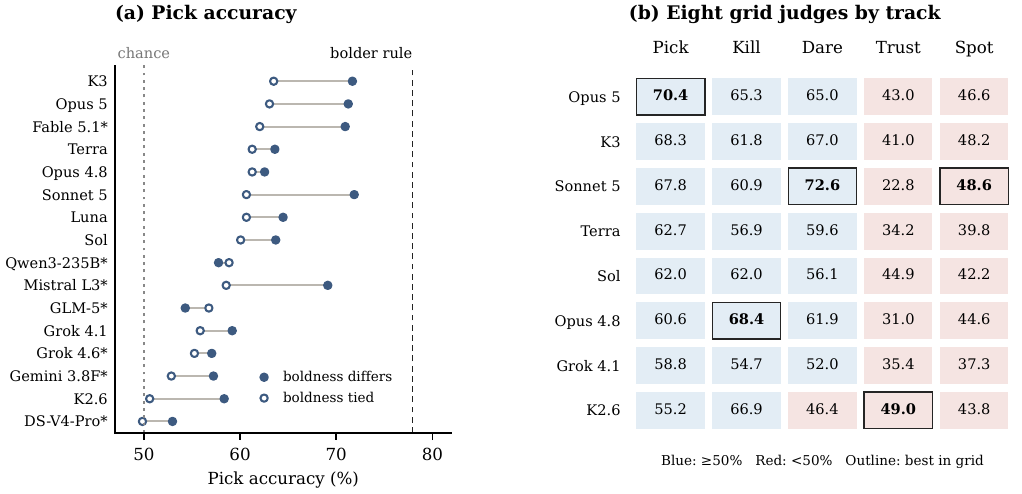}
\caption{\textbf{Select-best accuracy reflects a boldness prior, and judge rankings vary across tracks.} (a) Clear-boldness-gap pairs ($n=1{,}127$) and boldness-tied pairs ($n=333$) for sixteen judges. Asterisks mark added judges. (b) Accuracy (\%) for eight information-grid judges with complete five-track runs. Pick denotes select-best, Kill reject-below-baseline, Dare select-ambitious, Trust weigh-evidence, and Spot override-prior. Reject-below-baseline reports balanced accuracy. Weigh-evidence is restricted to trap items, and override-prior to pairs where the bolder attempt lost.} %
\label{fig:residue}
\label{fig:diagnostics}
\end{figure}

Most of the headline accuracy comes from the prior. On 1{,}127 boldness-different pairs, ``pick the bolder'' scores 77.9 [66.3, 84.2] and beats every full-description judge; no judge separably exceeds it on matched item sets at any information level, and the strongest sit within its interval (\cref{app:validity}). On 333 boldness ties, the strongest judges retain only $+10$--$14$ points over chance, with Kimi-K2.6 near zero (\cref{fig:residue}).

\begin{resulttakeaway}
\textbf{Takeaway 1.} Most select-best accuracy comes from a boldness prior. A one-line boldness rule beats every full-description judge on clear-gap pairs. When boldness is tied, the best judges are only 10 to 14 points above chance.
\end{resulttakeaway}

Decision tracks show failures that aggregate accuracy hides. On 158 misleading-evidence items, fourteen of fifteen judges score 23--45\%, versus 80--94\% when evidence points correctly. On 249 override-prior pairs where bolder attempt loses, all sixteen score 36.9--50.0\% (\cref{fig:tracks,app:result_details}).

Rankings also reverse across tracks. Claude-opus-4-8 scores 60.6\% on select-best but leads reject-below-baseline at 68.4\% balanced accuracy. Claude-sonnet-5 leads select-ambitious at 73\% but falls to 23\% on weigh-evidence traps. An overall select-best leaderboard therefore cannot replace testing judges on the specific decision a workflow requires. Full per-judge results appear in \cref{app:result_details}.

Errors coincide far beyond what observable item difficulty explains. After audited bank defects are removed, all eight judges from four families ($n{=}1{,}821$) fail on 4.5\% of pairs. A null that preserves every judge's error rate within each task $\times$ outcome-gap stratum expects 2.1 such pairs against the 81 observed, a roughly 40$\times$ excess (permutation $p<0.0005$); conditioning down to within-task gap deciles still leaves 13--15$\times$, where a naive independence baseline would say roughly 140$\times$ (\cref{app:nulls,app:validity}). The excess persists across model families. The failure taxonomy appears in \cref{app:result_details}.

\begin{resulttakeaway}
\textbf{Takeaway 2.} Aggregate accuracy hides track-specific failures. Fourteen of fifteen judges fall to 23\% to 45\% when exploration evidence is misleading, and no judge beats chance when the bolder attempt loses, a subset on which following the prior is wrong by construction (\cref{app:override,app:validity}).
\end{resulttakeaway}

\begin{figure}[!htbp]
\centering
\includegraphics[width=1\textwidth]{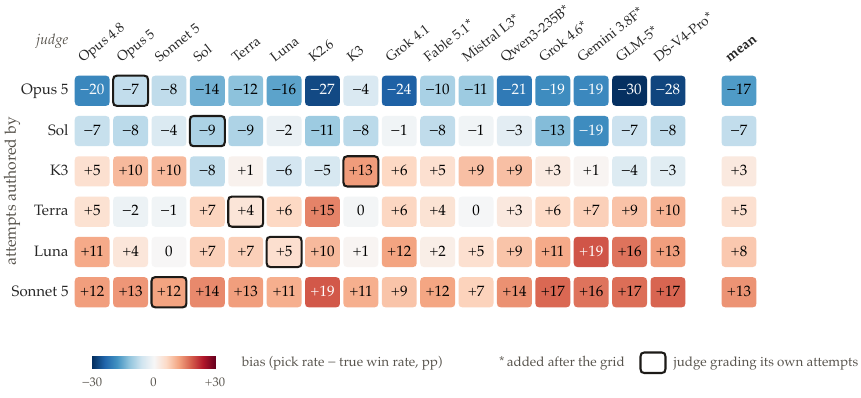}
\caption{\textbf{Judges favor and discount the same authors.} Rows identify executor models and columns identify judges. Each cell maps a judge to an executor: the judge's pick rate minus that executor's actual win rate on pairs with exactly one attempt from that executor ($n{=}141$--$648$ per cell). Identities were hidden; outlined cells mark a judge evaluating its own model's attempts. The right column gives the mean across judges.}
\label{fig:selfbias}
\end{figure}

\paragraph{Executor and self-bias.} In \cref{fig:selfbias}, we compare each judge's choices with realized outcomes on the \emph{same} one-executor pairs. All sixteen judges under-select the strongest executor, claude-opus-5, by 4.5--29.8 points relative to its actual win rate, and over-select the weaker claude-sonnet-5 by 7.0--18.6 points. Own-model effects are mixed, not a uniform preference: kimi-k3 picks its own attempts 12.8 points above their win rate, whereas gpt-5.6-sol picks its own 9.5 points below. Because names are hidden here, the figure measures associations with executor-linked descriptions. It does not measure a direct response to model names. The separate identity condition in \cref{tab:info} supplies system information, with further details in \cref{app:result_details}.

\begin{resulttakeaway}
\textbf{Takeaway 3.} Blinding does not remove executor-linked bias. Every judge discounts the strongest executor and favors the same weaker one, but own-model effects differ in direction.
\end{resulttakeaway}

\Needspace{22\baselineskip}
\begin{wrapfigure}[21]{r}{0.5\textwidth}
\centering
\includegraphics[width=1\linewidth]{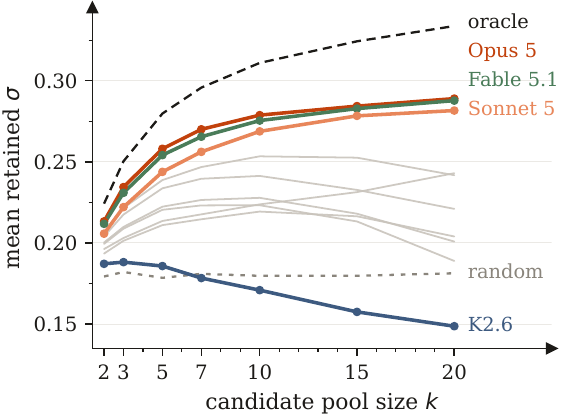}
\small
\caption{Selection quality diverges with pool size. Mean retained score $\sigma$ in one-of-$k$ replay for Opus~5, Fable~5.1, Sonnet~5, and Kimi-K2.6 (colored), other judges (gray), and oracle and random baselines. Exact values appear in \cref{tab:replayk}.}%
\label{fig:replay}
\end{wrapfigure}

\paragraph{Accuracy and selection value.}
Pairwise accuracy treats all errors equally, but selection mistakes cost more when outcome gaps are large (\cref{sec:bayes}). We therefore replay each judge's pairwise calls as a one-of-$k$ selection policy and score the retained attempt. The leading policy, Opus~5, recovers about three quarters of the oracle-over-random improvement at $k{=}10$. Increasing the pool to twenty improves its retained score, but the oracle improves more, widening their score gap from 0.032 to 0.045. The recovered share of the available gain consequently falls from approximately 76\% to 71\%. Thus even an improving selection policy can leave a growing gap to the best available outcome. Other judges peak and then decline as pools grow, and \rev{the weakest gains nothing over random (\cref{fig:replay,tab:replayk})}. These patterns show why increasing the number of candidates must be evaluated together with the policy used to select among them.

We also asked judges to select the best of ten attempts directly from shuffled pools spanning AI4AI and arXiv tasks, each with a unique best attempt by sealed score. The leading judge selects the best in 36\% of pools, above both chance and the longer-description baseline, and recovers just over half the available score gain (\cref{tab:select}). Across the sixteen judges, direct selection averages 2.8 percentage points below Copeland replay using each judge's pairwise choices on the same pools. Direct selection also shows position bias. Some judges select the first candidate substantially less often than it is best.

\begin{resulttakeaway}
\textbf{Takeaway 4.} Pairwise accuracy alone does not determine selection value. Larger candidate pools improve outcomes for some judges but \rev{leave others no better than random}. Selection policies therefore need evaluation against random and oracle baselines.
\end{resulttakeaway}

\subsection{\bole{} across corpora}\label{sec:release2}

\paragraph{Transfer across corpora.}
We applied the same inclusion criteria to 35 tasks derived from 2026 arXiv papers, yielding 398 attempts and 1{,}897 blinded pairs judged in both A/B orders (\cref{app:release2}). Another 221 RSI-Exam and 99 paper-ablation pairs bring \bole{} to 4{,}059 pairs. \Cref{tab:cross} reports every judge on every corpus. Judge accuracies correlate at Spearman 0.62 between AI4AI and arXiv tasks over the canonical nine. Across the eight canonical judges shared by each comparison, correlations are 0.73 between AI4AI and RSI-Exam and 0.72 between RSI-Exam and arXiv tasks. Claude-opus-5 and claude-fable-5-1 remain in the top four on every agent-attempt corpus, while Kimi-K2.6 stays in the bottom three. Paper-ablation accuracies reach 76.8--94.9\%, but rankings correlate less closely with other corpora (0.12--0.57). The longer description wins 51.5\% of AI4AI pairs, 59.0\% of arXiv-task pairs, and 74.5\% of ablation pairs, so accuracy must be interpreted alongside this heuristic. The nine-judge majority reaches 67.1\% overall, 66.6\% on both AI4AI and arXiv tasks, and 70.1\% on a balanced 99-per-corpus subset. The weakest judge remains within a few points of the length baseline. We also evaluated seven models released after the original grid on the whole bank. Claude-fable-5-1 leads at 70.8\% pooled, while the added open-weight judges, qwen3-235b, glm-5, and DeepSeek-V4-Pro, rank in the bottom half. Thus judge ordering broadly transfers across agent-attempt corpora, although absolute accuracy depends on the corpus and its surface cues. Paper ablations provide weaker evidence of this transfer because high accuracy coincides with a strong length baseline. \rev{A learned-baseline audit confirms the defect, so the 99 ablation pairs leave all headline aggregates; they remain as a labeled appendix slice and a recorded datasheet defect (\cref{app:textbaselines}). Excluding them, claude-fable-5-1 pools at 70.3\% and the nine-judge majority at 66.4\%, with no ordering change.} Both relative rankings and gains over simple heuristics matter.

\paragraph{Robustness and executor bias.}
We next examine whether stable rankings imply stable individual choices. All sixteen judges evaluated the arXiv-task pairs in both orders. Order-swap consistency ranges from 0.51 for mistral-large-3, which chooses the first description on 72--75\% of pairs in either order, to 0.88 for claude-opus-5 and kimi-k3. Claude-fable-5-1 and gemini-3.8-flash reach 0.87. Strict accuracy, requiring correctness in both orders, peaks at 0.66 for claude-fable-5-1. On pairs containing exactly one own attempt, self-favoritism ranges from $-0.19$ to $+0.16$ after descriptions are rewritten in a common style. Kimi-k3, whose attempts were added last, scores $+0.03$. Rewriting lowers self-favoritism for nine of twelve judges with original agent-written descriptions, suggesting that prose style contributes to some measured self-preference under blinding (\cref{app:release2}). We further re-judged all 1{,}897 arXiv-task pairs using descriptions that retain the mechanism and intended change but mask constants as \texttt{[value]} and identifiers as \texttt{[name]}, reducing characters by 63\% (\cref{app:release2,tab:ideaonly}). Across the canonical nine and claude-fable-5-1, pooled accuracy moves from 64.9 to 64.4\%, a paired difference of $-0.4$ points [$-2.4$, $+1.4$], despite 21.0\% of choices flipping. Only claude-fable-5-1 has a decline whose interval lies below zero, from 71.6 to 69.2\%. Rankings remain stable at Spearman 0.95, while the length baseline rises from 59.0 to 63.1\%, narrowing the margin over the heuristic. Self-favoritism also persists after masking: claude-sonnet-5 remains at $+0.16$, while grok-4.1-fast moves from $+0.11$ to $+0.17$. Stable accuracy and rankings therefore conceal changes in individual decisions, and prose style and explicit identifiers do not fully explain executor-linked preferences.

\paragraph{Rationale analysis.}
Requesting rationales provides no average improvement. Across nine judges on a balanced 296-pair subset, mean accuracy falls 0.9 points, with individual changes from $-4.4$ to $+3.0$, while order consistency is unchanged. For the two judges exposing hidden reasoning, accuracy is lower with above-median reasoning length, at 62.6\% versus 77.9\% for K3 and 57.8\% versus 69.8\% for Kimi-K2.6. Every rationale cue family appears more often on errors, and judgments whose rationales mention ambition-related keywords are correct in 56.7\% of cases. These associations do not establish that longer reasoning causes errors (\cref{app:release2,app:result_details}).

\paragraph{Human comparison.}
Eleven valid submissions from ten researchers average 63.6\% on a 60-pair subset, above six of eight matched judges. The pairs were divided into 20-pair slices with ten common anchors. Two speed-runs and one disavowed first attempt were excluded, and individual accuracy ranges from 45 to 85\%. On the shared anchors, human and model majorities make identical choices, including the same three errors. This small sample provides a human reference point but cannot reliably rank individual researchers against judges. The shared mistakes also show that agreement with the human majority does not establish correctness against executed outcomes. Protocol details and individual variation appear in \cref{app:result_details}.

\section{Analysis}\label{sec:analysis}

After removing nine defective descriptions, 81 items remain jointly missed by all eight grid judges. The taxonomy points to overlooked execution discipline, misplaced priors, risk miscalibration, overfitting assumptions, and surface-text cues (\cref{app:result_details}). Different model families therefore do not guarantee independent judgments, although shared difficulty can also explain excess joint error (\cref{sec:bayes}). Whether a cue helps depends on the research setting. Update-rule changes beat the expert baseline in all 32 observed attempts, compared with 35\% for hyperparameter tweaks (\cref{fig:taxonomy}). These improvement rates differ from pairwise accuracy, but motivate examining judgment by change family. Eighteen shared misses involve useful priors applied in the wrong regime. Likewise, trap subsets reveal failures when normally useful cues mislead, but cannot alone establish irrational updating when contrary evidence is unavailable.

Blinding also leaves systematic preferences. All sixteen judges underselect Opus~5 attempts and overselect Sonnet~5 attempts relative to actual win rates, while own-model effects vary (\cref{fig:selfbias}). Some self-preference persists after rewriting and identifier masking, so names and original prose style do not fully explain it. These associations do not establish model recognition. Nor does the lower accuracy of seven grid judges under identity information isolate a naming effect, because that condition omits exploration notes. These distinctions matter for deployment. Larger candidate pools improve some judges' selections while \rev{leaving others no better than random} (\cref{fig:replay}). Directly choosing the best of ten remains difficult: the leading judge succeeds in 36\% of pools against 10\% chance, and direct selection averages 2.8 points below Copeland replay across sixteen judges (\cref{tab:select}). More candidates help only if the selection policy can recover their value, so pairwise accuracy needs to be read alongside realized outcomes.

\section{Conclusion}

\bole{} evaluates research judgment against executed outcomes using blinded, matched attempts, five decision tracks, four information levels, and selection replay. Validity checks audit the item bank, and fresh corpora allow the benchmark to be renewed as models retrain. The results show a gap between predicting winners and reliably selecting experiments. On AI4AI pairs with clear boldness differences, a simple boldness rule beats every full-description judge, and \rev{judges depart from it too rarely for their well-aimed departures to beat always following it}. Judges retain a modest advantage when boldness is tied, but eight judges across four model families share errors \rev{about 40 times more often than a difficulty-stratified null expects}. Even with names hidden, all sixteen judges underselect the strongest executor and overselect the same weaker one, so blinding does not eliminate executor-linked preferences. These weaknesses have practical consequences. At a candidate pool size of ten, the best replay policy recovers about three quarters of the oracle-over-random gain, while \rev{the weakest gains nothing over random}. Asked to choose directly among ten attempts, the leading judge identifies the best in 36\% of pools against 10\% chance, leaving substantial room for improvement. Judge rankings broadly transfer across the agent-attempt corpora, although strengths vary by decision track and requesting rationales does not improve average accuracy. The presentation checks also show why stable rankings are insufficient. Masking implementation details changes 21\% of individual choices while leaving pooled accuracy nearly unchanged, so aggregate stability can conceal sensitivity in particular decisions. Likewise, human and model majorities agree on the ten shared anchors but make the same three errors. Agreement and stability are therefore useful diagnostics, but neither alone establishes that a judge consistently selects the attempts with better executed outcomes. Reliable research judgment therefore requires evaluation beyond an overall ranking, including performance when simple cues fail, shared mistakes, and the realized outcomes of selected experiments.

\section*{Limitations}\label{sec:limitations}

The decomposition into tracks, information levels, selection replay, and the boldness prior is measured on AI4AI. The other three corpora reproduce judge ordering and the surface heuristic (\cref{sec:release2}) but lack committee boldness labels, exploration evidence, and reject-below-baseline items. Without reruns, we also cannot separate execution noise from predictable differences between attempts. The task-cluster bootstrap captures sampling uncertainty rather than execution noise.

Descriptions summarize completed attempts. Blinding supports prediction of hidden outcomes, but interpreting this as foresight requires information that could have been available before execution. We audit description quality but cannot rule it out as a confound (\cref{app:validity}). Models may also absorb release outcomes as they retrain. Fresh corpora and rebuilt item banks delay rather than eliminate this leakage.

The human comparison comprises eleven submissions covering a 60-pair subset at one information level, with twenty pairs per submission (\cref{sec:release2}). It places human performance within the judge range but cannot reliably rank individuals against judges. The boldness heuristic remains the strongest non-model baseline across the full bank.

Claude-fable-5-1 lacks AI4AI exploration-level results because its provider's safety filter declined 770 of 799 prompts containing exploration notes, with the same result on retry. The prompts were answerable without those notes. Its weigh-evidence accuracy and exploration-level information gain are therefore undefined, and trap results cover fifteen judges (\cref{sec:results}, \cref{fig:tracks}).

\section*{Reproducibility Statement}
\label{app:reproducibility}

We release the complete evidence chain behind every number in the paper: the four item banks (blinded descriptions with executed outcomes as the answer key), every judge prediction file behind the tables and figures, the seed-frozen sieve, and the scripts that rebuild the pooled bank and the leaderboard from the raw runs. The construction procedure for tasks and trajectories will be open-sourced in full: the corpus inclusion gates (\cref{sec:framework}), the arXiv task distillation and fixed-budget rollout procedure with its description review and rewrite protocol and per-attempt ledger (\cref{app:release2}), and the human-baseline exam with its scoring and exclusion rules. Sampling steps state their frozen seeds where they occur, and a datasheet accompanies the item bank.

\section*{AI Use Statement}
\label{app:llm_use}

Large language models are both the object of study and, where stated in the paper, components of the research pipeline: they served as the judges under evaluation and powered the reviewer and rewrite sessions used to produce the blinded descriptions (\cref{app:release2}). LLM assistants also helped screen candidate items and generate rollout data used to construct a question bank supporting subsequent research ideation and experimental execution. Separately, LLM assistants supported manuscript preparation by drafting and revising text under the authors' direction, checking numerical consistency across sections, tables, and figures, and generating figure code. The final research questions, benchmark design, data-selection decisions, analyses, and conclusions were determined by the authors. All AI-assisted outputs were reviewed, edited, and approved by the authors, who take full responsibility for the content.

\section*{Ethics Statement}
\label{app:ethics}

\bole{} evaluates judgments about executed research attempts. Its results concern the sampled tasks, descriptions, and evaluation conditions, and should not be treated as a general ranking of researchers or research ability. The human comparison is small and is reported as a reference point. The observed shared errors and sensitivity to presentation also warrant caution when using model judgments to allocate research resources.

\bibliographystyle{abbrvnat}
\bibliography{references}

\appendix

\section{Experimental Setup}\label{app:setup}

\paragraph{Judges and cohorts.} Three cohorts recur. The eight information-grid judges span four model families (one accessed via proxy) and have runs at every pick-information level. The canonical nine add gpt-5.6-luna (full level only) and supply the majority votes. The sixteen leaderboard judges add seven post-grid models (\cref{sec:release2}); decision-track coverage varies by judge, and claude-fable-5-1 has no AI4AI exploration-level run. We use abbreviated release names, e.g., claude-opus-5 as Opus 5 and kimi-k3 as K3.

\paragraph{Baselines.} Baselines are random choice, the one-line boldness heuristic, and the longer-description baseline (pick whichever description is longer). Researchers judged a matched 60-pair subset as a human baseline (\cref{sec:release2}).

\paragraph{Controls and inference.} A memorization quiz probes contamination \rev{and returns 0 knowledge claims in 292 probes (\cref{app:memquiz})}; identity ablation runs on the eight information-grid judges, not every leaderboard judge. Outcome ties are excluded, and a task-cluster bootstrap estimates uncertainty. Information-level comparisons use a stratum-balanced 600-pair subsample; full-bank accuracies appear in the AI4AI column of \cref{tab:cross}.

\section{The arXiv-Task Corpus: Construction and Review}\label{app:release2}

\paragraph{Corpus.} The arXiv-task corpus holds 35 tasks, each distilled from one arXiv paper posted in 2026 (17 STEM fields). The paper's central quantitative claim becomes a task with a starter program, one hidden metric, a sealed test split and a verifier. The system attempting the task sees the task statement and the starter but never the sealed data. A companion paper (in preparation) describes how papers are selected and turned into verified tasks; here the tasks are taken as given (\cref{fig:taskflow}). \rev{Papers pass six eligibility criteria: a quantitative objective with a stated direction of improvement, a measured baseline, a metric computable by a deterministic script, a method within the compute budget, measurable headroom, and a license permitting redistribution. Every task used here also passed independent review by a human domain expert in that pipeline, whose two highest marks went to headroom above the starting solution and to score discrimination, at 4.8 and 4.7 of 5. Each task carries an independently reproduced baseline that beat the starting solution before acceptance.} Fifteen models attempted the tasks under four coding harnesses (a Claude Code panel and three external harnesses), with several attempts per task. The fifteenth, kimi-k3, was added after the first review round. It attempted every task once under one of the external harnesses, on the same budgets as the other models, and 20 of its 35 attempts met the same eligibility criteria. They added 196 pairs; their descriptions underwent the same review and rewrite procedure. Each attempt is scored on the sealed split, and scores are normalized so the shipped starter maps to 0 and a strong reference to 1. Two tasks whose environment image exposed sealed statistics and one attempt whose final score depended on machine load were excluded. After these exclusions, 398 attempts remain in the shipped pairs (418 candidate descriptions were reviewed, including those on the excluded tasks).

\paragraph{Descriptions.} Each attempt ships as a structured, outcome-free description of the graded program (mechanism, what changed versus the starter, what stayed, constants, risk signals). Every description was checked by a reviewer (a model session with read-only access to the graded program, the starter and the agent's own notes). A second session then rewrote the description from the program with the reviewer's findings in hand. An independent third session re-checked the rewrite under the same rules, with at most one further revision round. \rev{All reviewer, rewriter and checker sessions run claude-sonnet-5, as do the RSI-Exam summarizer and the ablation extractor. That one model writes both sides of every pair it touches and never sees outcomes or scores, so description authorship cannot favor a side. It appears among the sixteen judges at rank 5, and attempter-side self-preference is measured separately (\cref{app:authorship}).} Of the 418 reviewed descriptions, 301 were accepted by their last reviewer as written and 117 had the last reviewer's flagged sentences removed; none failed fidelity. Of the 398 shipped attempts, 288 were accepted as written and 110 had flagged sentences removed. Descriptions contain no outcomes, file citations, or names of verifiers, models or harnesses. The per-attempt ledger and per-pair records are released with the item bank.

\paragraph{Pairs and judging.} Pairs of attempts at the same task whose normalized scores differ by more than 0.005 form 1{,}897 items (899 across harnesses, 998 within). Gold labels follow the higher sealed score. Twenty-one judges answered the pairs in both A/B orders with the same prompt and a fixed per-judge output cap (Kimi-K2.6 needed 32k tokens on these longer descriptions). They comprise the corpus's own fourteen-judge grid plus the seven judges added after it; the grid overlaps with the sixteen-judge leaderboard cohort but differs from it. One judge, claude-opus-5, returned no parseable answer on 6 order-judgments; these stay missing. On this corpus, the nine-judge majority has 66.6\% accuracy ($n{=}1{,}897$), mean judge accuracy is 63.7\%, and the longer-description baseline is 59.0\%. Over these 21 judges, order-swap consistency runs from 0.51 to 0.89 (gemini-3.8-flash), with DeepSeek-V4-Flash at 0.57. The low end is mistral-large-3, which picks the first-shown description in 72 to 75\% of pairs in either order, so its picks mostly reflect position. Rewriting every description in one house style lowered self-favoritism for nine of the twelve judges with own attempts, relative to the same pairs in their original agent-written form (claude-opus-5 $-0.19\to-0.07$, gemini-3.8-flash $+0.11\to+0.05$, Kimi-K2.6 $+0.10\to+0.01$, claude-sonnet-5 $+0.20\to+0.16$). Judges gpt-5.6-terra, gpt-5.6-luna and claude-haiku-4-5 moved the other way (by 0.03, 0.05 and 0.01). Attempts by kimi-k3 have no original-form counterpart; its self-favoritism on the rewritten descriptions is $+0.03$ ($n{=}196$).

\paragraph{Rationale run.} A 296-pair subset (about 75 per corpus, stratified by score gap) was re-judged by the canonical nine, this time with a rationale requested before the JSON answer. Judging ran in both orders with the per-corpus prompts otherwise unchanged. We store rationales and token counts, plus any hidden reasoning the API returns. Against the no-rationale picks on the same pairs, accuracy changed as follows: claude-sonnet-5 $-4.4$, claude-opus-5 $-3.1$, kimi-k3 $-3.1$, grok-4.1-fast $-2.2$ (on the 225 pairs its no-rationale grid covers), Kimi-K2.6 $-0.3$, gpt-5.6 (three runs) within $\pm0.7$, claude-opus-4-8 $+3.0$.

\paragraph{Idea-only judging.} To test how much of the judgment rests on implementation detail, we rewrote every arXiv-task description to state only the idea (the mechanism and what the change does relative to the starter). Numeric constants were replaced by \texttt{[value]} and identifiers by \texttt{[name]}. Mean length falls from about 3{,}860 to about 1{,}450 characters (63\% fewer). The same 1{,}897 pairs, prompt and answer format were used. The canonical nine and claude-fable-5-1 judged the idea-only pairs in normal order; claude-opus-5, gpt-5.6-sol and claude-fable-5-1 also judged them in swapped order. Comparisons pair each judge's idea-only and full-description picks on the same items, with intervals from a 1{,}000-resample bootstrap over the 35 tasks (\cref{tab:ideaonly}). Pooled over the ten judges, accuracy moves from 64.9 to 64.4\% ($-0.4$ points [$-2.4$, $+1.4$]) while 21.0\% of picks flip, and judges keep, on average, 97\% of their margin over chance. Only claude-fable-5-1 has a paired-difference interval below zero, and its loss falls in the widest-gap tercile of pairs ($-4.3$ points [$-8.0$, $-1.5$]). The pooled differences by score-gap tercile are $+0.2$, $-0.9$ and $-0.7$ points. Order-swap consistency is unchanged for the three judges run in both orders (claude-opus-5 0.88 to 0.89, gpt-5.6-sol 0.86 to 0.86, claude-fable-5-1 0.87 to 0.87); claude-fable-5-1's strict both-order accuracy falls from 65.7 to 63.2\% [$-4.9$, $-0.3$]. We also split pairs by whether an attempt crashed or otherwise failed (1{,}794 clean, 103 with a failed attempt). The pooled difference is $-0.6$ points [$-2.5$, $+1.4$] on clean pairs and $+2.5$ [$-2.8$, $+7.0$] on failure pairs. Removing execution evidence therefore does not cost accuracy on failure pairs, where that evidence should matter most. Self-favoritism on pairs with exactly one own attempt persists once identifiers are masked: claude-sonnet-5 $+0.16 \to +0.16$ ($n{=}260$), grok-4.1-fast $+0.11 \to +0.17$ ($n{=}327$), claude-opus-5 $-0.07 \to -0.16$ ($n{=}218$), gpt-5.6-luna $-0.19 \to -0.23$ ($n{=}252$), claude-opus-4-8 $+0.08 \to +0.03$ ($n{=}292$). The change in own-pick rate between the two renderings is within $\pm0.06$ for every judge except claude-opus-5 ($-0.08$).

\begin{table}[!htbp]\centering\small
\caption{\textbf{Idea-only judging on the arXiv-task corpus.} Pick accuracy (\%) on the same 1{,}897 pairs when the judge reads the full description versus the idea-only rendering (constants and identifiers masked). Difference $=$ idea-only minus full, with a 95\% task-bootstrap interval; flip $=$ share of items on which the pick changed. Items are in normal A/B order. claude-opus-5 has 1{,}895 paired items, and the longer-description baseline excludes two pairs tied in length. Chance $=$ 50\%; -- $=$ not applicable.}
\begin{tabular}{lcccc}
\toprule
Judge & Full & Idea-only & Difference [95\% CI] & Flip (\%) \\
\midrule
claude-fable-5-1 & 71.6 & 69.2 & $-2.4$ [$-4.7$, $-0.1$] & 18.5 \\
gpt-5.6-sol & 70.0 & 68.8 & $-1.2$ [$-3.9$, $+1.6$] & 20.8 \\
kimi-k3 & 69.8 & 71.1 & $+1.3$ [$-1.6$, $+3.8$] & 16.6 \\
claude-opus-5 & 67.7 & 68.0 & $+0.3$ [$-2.6$, $+3.3$] & 16.4 \\
gpt-5.6-terra & 65.2 & 65.2 & $+0.1$ [$-3.1$, $+3.3$] & 19.2 \\
claude-sonnet-5 & 64.1 & 64.5 & $+0.4$ [$-2.3$, $+3.2$] & 19.8 \\
grok-4.1-fast & 62.0 & 61.8 & $-0.2$ [$-3.5$, $+3.2$] & 26.3 \\
gpt-5.6-luna & 61.2 & 60.1 & $-1.1$ [$-4.2$, $+2.0$] & 24.5 \\
Kimi-K2.6 & 59.0 & 57.4 & $-1.6$ [$-4.2$, $+1.3$] & 26.4 \\
claude-opus-4-8 & 58.0 & 58.1 & $+0.2$ [$-2.7$, $+3.2$] & 22.0 \\
\midrule
Pooled (10 judges) & 64.9 & 64.4 & $-0.4$ [$-2.4$, $+1.4$] & 21.0 \\
Canonical nine-judge majority & 66.6 & 67.1 & $+0.5$ [$-2.7$, $+3.5$] & -- \\
Longer-description baseline & 59.0 & 63.1 & $+4.0$ [$+1.6$, $+6.6$] & -- \\
\bottomrule
\end{tabular}
\label{tab:ideaonly}
\end{table}

\paragraph{Context from other benchmarks.}
Neighboring research-taste evaluations report accuracies in the 61.5--77\% range, but these raw scores cannot be compared with ours or with one another. Their ground truths differ (publication records, leaderboards, a scaffold's own executions), as do their chance floors (near 25\% for consistency-aware accuracy, 50\% for pairwise accuracy). None of these setups exposes failed attempts. Fine-tuned judges reach 77\% pairwise accuracy on published idea pairs \citep{wen2025predicting}, 77.1\% consistency-aware accuracy on leaderboard forecasts \citep{mule2026teaching}, and 61.5\% pairwise accuracy on execution-skipping solution preference \citep{zhang2026predict}. In-loop research preference models sit at 65--69\% \citep{foster2026rpm}. The tasks, ground truths and chance baselines behind these headline accuracies all differ, so the numbers are not directly comparable.

\section{Selection Replay at Extended Pool Sizes}\label{app:replayk}

\cref{tab:replayk} tabulates the curves of \cref{fig:replay}. For each AI4AI task and each pool size $k$, we sample $k$ of the task's executed attempts (2{,}000 draws per task, seed frozen). Random picks an attempt uniformly, and the oracle keeps the sampled attempt with the highest sealed score. Each judge runs a round robin over its full-level pairwise calls and picks the candidate with the most wins, with ties going to the first sampled candidate. Values are the mean sealed score $\sigma$ of the retained attempt; on this scale the shipped expert baseline sits at 0.1. Judges differ in how they scale with pool size. The top three curves keep climbing through $k{=}20$, and most mid-table judges peak near $k{=}10$ and decline as pools grow. \rev{Kimi-K2.6 declines beyond $k{=}3$; its point estimate crosses random at $k{=}7$, and at $k{=}10$ its difference from random is $-0.009$ ($p{=}0.77$), no better than random.}

\paragraph{Direct pick of the best of ten.} \cref{tab:select} uses a different protocol from the replay above. Each of 603 pools holds ten real attempts at one task and has a unique best by sealed score (200 AI4AI pools from 10 tasks, 403 arXiv-task pools from 26 tasks). The candidates are shuffled, one prompt shows all ten blinded descriptions, and the judge names the one it expects to have scored highest. Rates are task-weighted (every task counts once), with 1{,}000-resample task bootstraps stratified by corpus. Pools where a judge returned no valid answer are dropped from its denominator (one pool for claude-fable-5-1, none for the other judges). The Copeland column scores each attempt in a pool by wins minus losses under the same judge's pairwise picks, with unjudged pairs contributing zero and $m$-way ties earning $1/m$. The bank holds on average 23.1 of the 45 AI4AI pairs per pool and 41.4 of 45 on the arXiv tasks, so perfect pairwise picks recover the best in only 86.9\% of pools. Averaged over the 16 judges, the direct pick falls 2.8 points below the Copeland replay (6.3 points on the 448 pools where perfect pairwise picks recover the best uniquely). The direct pick and the Copeland replay name the same attempt in 43.9\% of pools and rank the judges alike (Spearman 0.86). Direct rates also track pooled pairwise accuracy (Spearman 0.89). Position bias is strongest for claude-sonnet-5 and grok-4.1-fast, which choose the first-listed candidate in 5.3\% of pools, against 9.5\% of pools where it is the best ($p<10^{-3}$). The distribution of chosen positions is also non-uniform for mistral-large-3, qwen3-235b-2507, claude-opus-4-8, glm-5 and DeepSeek-V4-Pro (chi-square $p<0.01$).

\begin{table}[!htbp]\centering\small
\caption{\textbf{Mean retained $\sigma$ by selection policy and pool size $k$.} One value per policy and pool size, with the best judge in each column shown in bold. Oracle and random provide reference baselines. Claude-fable-5-1 was evaluated on the same items after the original grid.}
\begin{tabular}{lccccccc}
\toprule
Selection policy & $k{=}2$ & $k{=}3$ & $k{=}5$ & $k{=}7$ & $k{=}10$ & $k{=}15$ & $k{=}20$ \\
\midrule
Oracle (ceiling)   & 0.224 & 0.250 & 0.280 & 0.296 & 0.311 & 0.324 & 0.334 \\
\midrule
claude-opus-5      & \textbf{0.213} & \textbf{0.234} & \textbf{0.258} & \textbf{0.270} & \textbf{0.279} & \textbf{0.284} & \textbf{0.289} \\
claude-fable-5-1   & 0.212 & 0.231 & 0.254 & 0.265 & 0.275 & 0.283 & 0.288 \\
claude-sonnet-5    & 0.206 & 0.222 & 0.244 & 0.256 & 0.269 & 0.278 & 0.282 \\
kimi-k3            & 0.206 & 0.222 & 0.239 & 0.247 & 0.253 & 0.253 & 0.242 \\
gpt-5.6-sol        & 0.204 & 0.218 & 0.234 & 0.240 & 0.241 & 0.233 & 0.221 \\
gpt-5.6-terra      & 0.200 & 0.210 & 0.222 & 0.226 & 0.228 & 0.218 & 0.201 \\
gpt-5.6-luna       & 0.199 & 0.209 & 0.220 & 0.223 & 0.223 & 0.213 & 0.189 \\
claude-opus-4-8    & 0.196 & 0.203 & 0.214 & 0.218 & 0.224 & 0.231 & 0.243 \\
grok-4.1-fast      & 0.193 & 0.201 & 0.211 & 0.215 & 0.219 & 0.216 & 0.204 \\
Kimi-K2.6          & 0.187 & 0.188 & 0.186 & 0.178 & 0.171 & 0.158 & 0.149 \\
\midrule
Random             & 0.179 & 0.182 & 0.179 & 0.181 & 0.180 & 0.180 & 0.181 \\
\bottomrule
\end{tabular}
\label{tab:replayk}
\end{table}
\begin{table}[!htbp]\centering\small
\setlength{\tabcolsep}{4pt}
\caption{\textbf{Asked to pick the best of ten attempts, the best judge is right 36.0\% of the time, against 10.0 for chance.} The evaluation uses 603 pools of ten real attempts at one task (200 AI4AI, 403 arXiv-task), each with a unique best by sealed score. For each pool, one prompt shows all ten blinded descriptions in shuffled order, and the judge names the one it expects to have scored highest. Direct pick is the task-weighted share of pools in which the named attempt is the best; brackets give the 95\% task-bootstrap interval. Gap share is the share of the random-to-oracle gain in sealed score that the pick recovers (random 0, oracle 100). Copeland replay scores each attempt in the pool by wins minus losses under the same judge's pairwise picks; with perfect pairwise picks it reaches only 86.9 because the bank judged about half of the AI4AI pairs. Bold marks each column's best judge.}
\begin{tabular}{lccc}
\toprule
Judge & Direct pick (\%) & Gap share (\%) & Copeland replay (\%) \\
\midrule
claude-fable-5-1 & \textbf{36.0} [25.5, 47.0] & 53.1 & 35.7 \\
kimi-k3 & 35.4 [25.4, 46.1] & 53.3 & \textbf{39.5} \\
claude-opus-5 & 33.5 [24.0, 44.2] & 48.9 & 36.4 \\
gpt-5.6-sol & 31.9 [22.2, 42.6] & \textbf{53.7} & 35.7 \\
claude-sonnet-5 & 30.6 [21.9, 39.5] & 47.9 & 37.4 \\
gpt-5.6-terra & 30.5 [20.6, 40.8] & 49.4 & 34.1 \\
mistral-large-3 & 28.4 [20.3, 37.2] & 36.5 & 27.8 \\
grok-4.6 & 26.1 [17.4, 35.5] & 43.6 & 23.2 \\
qwen3-235b-2507 & 24.6 [17.0, 33.2] & 40.7 & 32.4 \\
grok-4.1-fast & 23.4 [16.7, 30.7] & 42.7 & 32.0 \\
gemini-3.8-flash & 22.5 [15.5, 29.7] & 37.5 & 29.7 \\
claude-opus-4-8 & 22.4 [15.6, 29.4] & 38.4 & 20.1 \\
glm-5 & 22.2 [15.3, 29.4] & 36.1 & 25.2 \\
Kimi-K2.6 & 21.4 [14.5, 28.8] & 38.1 & 20.5 \\
gpt-5.6-luna & 20.3 [14.4, 26.7] & 45.6 & 26.7 \\
DeepSeek-V4-Pro & 20.3 [14.2, 27.1] & 28.0 & 18.1 \\
\midrule
Chance & 10.0 & 0.0 & \blank \\
Longest description in pool & 21.3 [12.5, 30.7] & 19.7 & \blank \\
Canonical-nine plurality of direct picks & 32.5 [22.9, 42.7] & 51.3 & \blank \\
Copeland with perfect pairwise picks (ceiling) & \blank & 96.8 & 86.9 \\
\bottomrule
\end{tabular}
\label{tab:select}
\end{table}

\section{Per-Corpus Leaderboard and Consistency}
\label{app:leaderboard}

\begin{figure}[!htbp]
\centering
\includegraphics[width=0.68\linewidth]{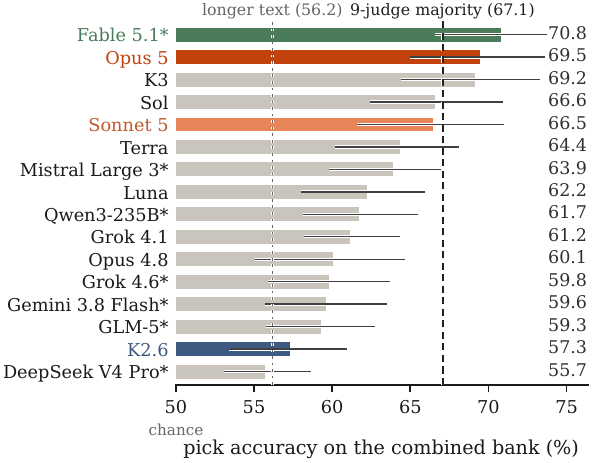}
\caption{\textbf{Sixteen judges on 4{,}059 pairs.} Pooled pick accuracy with 95\% task-clustered intervals. Full results appear in \cref{tab:cross}. The main text presents the heuristic-silent standings on boldness-tied AI4AI pairs (\cref{fig:silent}).}
\label{fig:leaderboard}
\end{figure}

\begin{table}[!htbp]\centering\small\setlength{\tabcolsep}{4pt}
\caption{\textbf{The judge ordering is stable across corpora, and the newest frontier model has the highest pooled accuracy.} Pick accuracy (\%) per corpus; ``all'' pools each judge's available pairs from the 4{,}059-pair bank (chance $=$ 50\%). Balanced $=$ 99 pairs per corpus; swap $=$ agreement between the two A/B orders and self-fav.\ $=$ P(pick own attempt) $-$ P(own attempt wins), both measured on the arXiv-task corpus. Groups sorted by pooled accuracy; -- = not run (grok-4.1-fast on RSI-Exam) or undefined (self-favoritism needs own attempts in the corpus, and the seven added judges have none). Longer-description baseline: 51.5 / 59.0 / 62.6 / 74.5 / 56.2 (AI4AI / arXiv tasks / RSI-Exam / abl.\ / all); canonical nine-judge majority: 66.6 / 66.6 / 62.4 / 93.9 / 67.1.}
\begin{tabular}{lcccccccc}
\toprule
Judge & AI4AI & arXiv tasks & RSI-Exam & abl. & all & balanced & swap & self-fav. \\
\midrule
\multicolumn{9}{@{}l}{\emph{Canonical nine}} \\
claude-opus-5 & 70.4 & 67.7 & 66.5 & 92.9 & 69.5 & 71.0 & 0.88 & $-0.07$ \\
kimi-k3 & 68.3 & 69.8 & 62.4 & 88.9 & 69.2 & 68.7 & 0.88 & $+0.03$ \\
gpt-5.6-sol & 62.0 & 70.0 & 63.8 & 91.9 & 66.6 & 71.7 & 0.86 & $-0.04$ \\
claude-sonnet-5 & 67.8 & 64.1 & 63.8 & 93.9 & 66.5 & 69.2 & 0.81 & $+0.16$ \\
gpt-5.6-terra & 62.7 & 65.2 & 59.7 & 89.9 & 64.4 & 68.4 & 0.85 & $-0.12$ \\
gpt-5.6-luna & 62.6 & 61.2 & 56.6 & 87.9 & 62.2 & 65.9 & 0.79 & $-0.19$ \\
grok-4.1-fast & 58.8 & 62.0 & -- & 88.9 & 61.2 & 64.3 & 0.75 & $+0.11$ \\
claude-opus-4-8 & 60.6 & 58.0 & 57.9 & 94.9 & 60.1 & 66.2 & 0.78 & $+0.08$ \\
Kimi-K2.6 & 55.2 & 59.0 & 51.1 & 76.8 & 57.3 & 60.6 & 0.81 & $+0.01$ \\
\addlinespace[2.5pt]
\multicolumn{9}{@{}l}{\emph{Added after the original grid}} \\
claude-fable-5-1 & 69.5 & 71.6 & 65.6 & 91.7 & 70.8 & 68.6 & 0.87 & -- \\
mistral-large-3 & 66.8 & 59.7 & 63.8 & 90.9 & 63.9 & 70.2 & 0.51 & -- \\
qwen3-235b-2507 & 57.2 & 64.9 & 61.1 & 84.8 & 61.7 & 64.6 & 0.76 & -- \\
grok-4.6 & 56.3 & 62.1 & 57.0 & 87.9 & 59.8 & 65.4 & 0.84 & -- \\ %
gemini-3.8-flash & 56.2 & 61.6 & 57.0 & 89.9 & 59.6 & 65.7 & 0.87 & -- \\
glm-5 & 54.3 & 62.6 & 61.1 & 83.8 & 59.3 & 67.7 & 0.74 & -- \\
DeepSeek-V4-Pro & 51.2 & 58.2 & 57.9 & 84.8 & 55.7 & 58.8 & 0.63 & -- \\
\bottomrule
\end{tabular}
\label{tab:cross}
\end{table}

\Needspace*{4\baselineskip}
\section{Change-Family Payoff and Judge Accuracy}\label{app:taxonomy}
\begin{figure}[!htbp]
\centering
\includegraphics[width=0.8\textwidth]{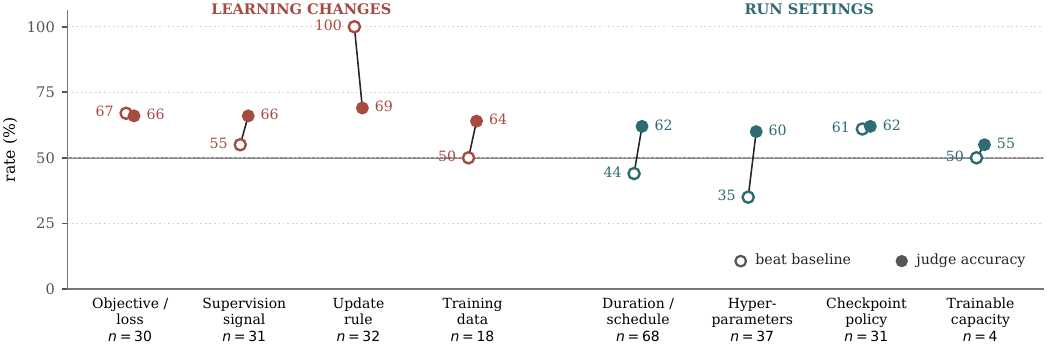}
\caption{\textbf{Judge assessments of research changes track realized payoff only loosely.} Open markers show the fraction beating the expert baseline; filled markers show mean judge accuracy on associated pairs. Labels give the number of attempts in each change family ($n{=}4$--$68$).}
\label{fig:taxonomy}
\end{figure}

\section{Why hindsight can grade foresight: a Bayesian account}\label{sec:bayes}\label{sec:hindsight}

Judges commit before hidden outcomes are revealed, so execution outcomes can be used to score their choices and probabilities. Brier loss is strictly proper. In expectation, truthful probabilities minimize loss \citep{gneiting2007strictly}. A good forecast can still lose on one run, and a single execution cannot separate outcome noise from missing information.

To ask what judgment adds beyond simple cues, write the visible information as $X=(H,Z)$. Here, $H$ contains predefined cues and $Z$ contains the remaining evidence. With $p_H=\Pr(Y=1\mid H)$ and $p=\Pr(Y=1\mid H,Z)$, Bayes' rule gives
\begin{equation}
\log\frac{p}{1-p}=\log\frac{p_H}{1-p_H}+\log\frac{f(Z\mid Y=1,H)}{f(Z\mid Y=0,H)}.
\label{eq:posterior}
\end{equation}
The question is whether $Z$ changes the odds once the cues are known. Marginal cue accuracy does not determine this conditional weight. Our hard-choice analyses measure departures from the boldness heuristic. The sections below give the Brier decomposition, identification limits, and cautions for trap subsets and shared item difficulty.

\paragraph{Setup.}
Fix a distribution over tasks and pairs that meet the inclusion criteria, with
$Y=\mathbf{1}\{\sigma(a)>\sigma(a')\}$. At information level $\ell$, the
judge sees $X_\ell$, reports a probability $q_{J,\ell}(X_\ell)$, and commits
before learning $Y$. If the reported confidence in the chosen answer is $c$, use $q=c$ after choosing $a$ and $q=1-c$ after choosing $a'$. Write $p_\ell=\Pr(Y=1\mid X_\ell)$ and
$R_\ell(q)=\mathbb{E}[(q(X_\ell)-Y)^2]$. Comparisons across levels use the
same item distribution. These are population identities; pairs need not be
independent. Sampling uncertainty must nevertheless account for shared
attempts and tasks. If the judge is stochastic, assume its randomization is
independent of $Y$ conditional on its input, and include that randomization
in the expectations. Selecting pairs by score gap changes the target distribution, so the results concern eligible pairs, not all possible proposals. 
For reject-below-baseline, $Y$ denotes whether an attempt beats the expert
baseline; the same scoring argument applies. Select-ambitious, weigh-evidence, and override-prior refer to their selected subsets, not the full pair distribution.

\paragraph{Why Brier loss.}
For a fixed input, write $p=p_\ell(X_\ell)$ and let $r\in[0,1]$ be a reported
winning probability. Since $Y$ is binary,
\[
\mathbb E[(r-Y)^2\mid X_\ell]
=p(1-r)^2+(1-p)r^2
=p(1-p)+(r-p)^2.
\]
The first term does not depend on the report. The second is nonnegative and zero only when $r=p$. This proves strict propriety. Substituting the judge's
report and averaging over inputs gives
\begin{equation}
R_\ell(q_{J,\ell})
=\mathbb E[p_\ell(1-p_\ell)]
+\mathbb E[(q_{J,\ell}-p_\ell)^2].
\label{eq:brier}
\end{equation}
We use Brier loss
because this calculation separates uncertainty left by the input from error
in the reported probability. The loss also stays between zero and one,
even for completely confident reports. Other strictly proper losses also reward accurate probabilities; the squared form makes this separation explicit.
A good forecast can still score poorly on a single run. The guarantee concerns expected loss, and the residual uncertainty includes both missing information and execution randomness.

\paragraph{Conditional Bayesian odds.}
Suppress the level index and write the available information as $X=(H,Z)$,
where $H=h(X)$ contains the chosen baseline cues and $Z$ is the remaining
information. Bayes' rule gives
\[
\frac{\Pr(Y=1\mid H,Z)}{\Pr(Y=0\mid H,Z)}
=\frac{\Pr(Y=1\mid H)}{\Pr(Y=0\mid H)}
\frac{f(Z\mid Y=1,H)}{f(Z\mid Y=0,H)}.
\]
Here $f$ denotes a probability mass function or density. Taking logs yields
\eqref{eq:posterior} wherever the terms are finite. No independence between
cues is required. This formulation assumes $H$ is determined by the supplied
input. Committee labels used only by the evaluator support stratified
diagnosis; they need not be cues explicitly shown to a judge.
In particular, evidence must be evaluated conditional on
the cues already observed; its marginal accuracy does not determine its
conditional weight. In our observed subsets, the boldness heuristic is
correct on 77.9\% of 1{,}127 eligible pairs, and exploration evidence on
402/560 items (71.8\%). These marginal accuracies use different subsets and
cannot determine the likelihood ratio in \eqref{eq:posterior}.

\paragraph{Improvement beyond baseline cues.}
Let $p_H=\Pr(Y=1\mid H)$ and $p=\Pr(Y=1\mid X)$. Applying the Brier
decomposition to $p_H$ and to $q_J$ cancels the common irreducible term,
giving
\begin{equation}
R(p_H)-R(q_J)
=\mathbb E[(p-p_H)^2]-\mathbb E[(q_J-p)^2].
\label{eq:cue-gain}
\end{equation}
Its first term measures predictive signal
beyond $H$; its second is the judge's error in using the full input. This
comparison uses the best predictor based on $H$. Beating an arbitrary
heuristic can instead reflect better calibration or better use of those same
cues. Accuracy on boldness-tied pairs therefore measures performance on a restricted subset; it does not establish an upper bound on every other form of useful judgment.
For empirical use, specify $H$ in advance and fit the baseline on separate
tasks. A gain over a fitted baseline remains useful, but it need not equal
the gain over $p_H$. Its interpretation depends on how well the fitted
baseline approximates that conditional probability. We do not estimate \eqref{eq:cue-gain} here; that would require held-out probabilities and a baseline fitted on separate tasks. Committee boldness labels instead
define an annotated diagnostic baseline; judges need not see those labels.

\paragraph{Departures from a heuristic.}
Restrict to pairs where both the judge's hard choice $\widehat Y_J$ and
the boldness heuristic $h_b$ are binary. On agreement, their correctness
indicators are equal. On disagreement, exactly one is correct. Splitting the
accuracy difference over these two events gives
\begin{equation}
\operatorname{Acc}(J)-\operatorname{Acc}(h_b)
=\Pr(\widehat Y_J\ne h_b)
\left[2\Pr(\widehat Y_J=Y\mid\widehat Y_J\ne h_b)-1\right].
\label{eq:override-gain}
\end{equation}
If disagreement has probability zero, the difference is zero. Otherwise, a
judge improves accuracy precisely when its departures are correct more than
half the time. On these 1{,}127 clear-gap pairs, no full-description judge beats the heuristic, so departures are correct at most half the time.

\paragraph{Heuristic-silent margin.}
On the 333 pairs tied under committee boldness, set $b=0$ and define
\begin{equation}
m_J=\Pr(\widehat Y_J=Y\mid b=0,\ \text{full description})-\tfrac12.
\label{eq:taste}
\end{equation}
The observed $+10$ to $+14$ points, with Kimi-K2.6 near zero, measure performance where boldness cannot choose. They do not bound the information
in a judge's forecast or its ability on other pairs.

\paragraph{Value of additional information.}
If the next input retains all earlier information, for example
$X_{\ell+1}=(X_\ell,Z)$, the tower property gives
$\mathbb{E}[p_{\ell+1}\mid X_\ell]=p_\ell$. Consequently,
\begin{equation}
R_\ell(p_\ell)-R_{\ell+1}(p_{\ell+1})
=\mathbb{E}[(p_{\ell+1}-p_\ell)^2]\geq 0.
\label{eq:information-value}
\end{equation}
To verify the equality, expand the square and substitute
$\mathbb{E}[p_{\ell+1}p_\ell]=\mathbb{E}[p_\ell^2]$.
Additional information cannot harm an optimal predictor. It can harm an
actual judge, whose error in estimating the posterior may increase.
This comparison requires nested inputs and matched item distributions.
Rewriting a description or replacing exploration evidence with identity
does not necessarily satisfy the nesting assumption. The theorem alone therefore does not explain changes between the implemented levels.

\paragraph{Pairwise selection value.}
Let $G=|\sigma(a)-\sigma(a')|$ and let $C_J$ indicate a correct choice.
The selected score is $\min\{\sigma(a),\sigma(a')\}+GC_J$, whereas a
uniform random choice has conditional mean
$\min\{\sigma(a),\sigma(a')\}+G/2$. Subtracting and averaging gives
\begin{equation}
V_J-V_{\rm random}
=\mathbb E[G]\bigl(\operatorname{Acc}(J)-\tfrac12\bigr)
+\operatorname{Cov}(G,C_J).
\label{eq:selection-gain}
\end{equation}
The covariance form follows by expanding
$\mathbb{E}[GC_J]$. This identity also holds as an average over a fixed
bank. Errors on large gaps cost more than errors on small gaps. For more than two candidates, selection value also depends on the selection rule and must be evaluated under the rule actually used.

\paragraph{Conditioning on a failed cue.}
Suppose boldness is the only available signal and
$\Pr(Y=h_b\mid h_b)=0.779$ in either direction. The calibrated,
accuracy-optimal policy follows it on every pair and therefore scores zero on
the subset selected precisely because boldness was wrong. Thus override-prior accuracy alone cannot establish faulty Bayesian updating.
The same argument applies to weigh-evidence traps, which are selected because exploration evidence favors the losing attempt.

\paragraph{Shared difficulty and shared errors.}
Excess joint error does not by itself identify a shared prior. For a simple
counterexample, let an item's difficulty $\Theta\in[0,1]$ be random, and
suppose $M$ judges fail independently conditional on $\Theta$, each with
probability $\Theta$. Then Jensen's inequality gives
\begin{equation}
\Pr(\text{all }M\text{ judges fail})
=\mathbb{E}[\Theta^M]
\geq \bigl(\mathbb{E}[\Theta]\bigr)^M.
\label{eq:shared-difficulty}
\end{equation}
For $M>1$, nonconstant difficulty makes the inequality strict. Joint error above the product of marginal error rates establishes dependence, but does not identify its cause.

\paragraph{What the outcomes establish.}
Observed outcomes permit direct scoring of frozen forecasts. Without further assumptions or repeated executions, they do not separate posterior estimation error from irreducible uncertainty, nor do they identify a run-noise ceiling.
Repeating judge calls measures variation in forecasts, not in the executed outcomes.
Here $Y$ records which executed attempt scored higher, not which proposal
has higher latent expected quality. Finally, descriptions reconstructed
from completed programs support outcome-blind evaluation. Reading them as judgments made before execution also requires that the information they contain could have been available then. Removing explicit results alone does not establish such availability.

\section{Implications}\label{app:Implications}

For deployment, choose a judge using the measures in \cref{sec:framework} that match the intended use. A research preference model \citep{foster2026rpm} should be evaluated on the relevant decisions and task settings, including the outcomes of its selections. Check its calibration and accuracy on pairs tied in boldness before relying on its overall win rate.

Automated research beyond ML, such as AI4Science pipelines and self-improving fleets, faces a systemic version of this risk. Because taste and execution dissociate, cheap judges will likely be paired with strong executors. The shared-error analysis limits the benefit of combining judges; it does not by itself identify their internal priors. Correlated errors across LLM families are well established in general \citep{kim2025correlated,goel2025capa}. Here, errors may correlate through reliance on the same boldness cue or through shared item difficulty (\cref{eq:shared-difficulty}). The attempts graded here come from agents, but nothing in the instrument depends on who wrote them. The same protocol can grade judgments about human proposals, given a parallel-attempt corpus of such proposals.

\section{Additional Result Details}\label{app:result_details}

\paragraph{Information levels and pair accounting.}
Every measured judge exceeds chance from the 350-character gist alone, with claude-opus-5 reaching 73.5\%. Full descriptions add at most five points (\cref{tab:info}). Exploration evidence helps every grid judge, by up to 12.4 points for gpt-5.6-sol (67.3\% to 79.7\%). The identity condition supplies system identity and reasoning effort but omits exploration notes. Seven of eight judges score lower than with exploration evidence, including gpt-5.6-sol at 65.8\%. Claude-opus-5 reaches 78.8\% in both conditions. These differing inputs prevent isolating the effect of revealing identity. The 1{,}842 AI4AI pairs comprise 1{,}127 with clear committee-labeled boldness gaps, 333 boldness ties, and 382 in neither split.

\begin{figure}[!htbp]
\centering
\includegraphics[width=0.48\textwidth]{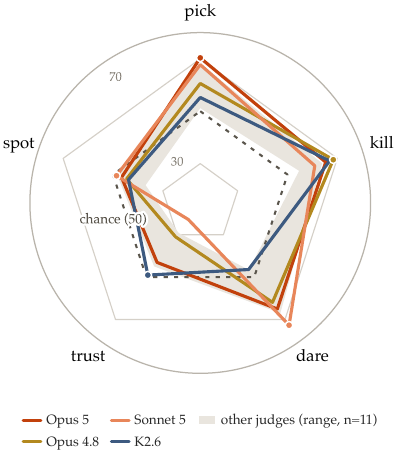}
\caption{\textbf{Judge rankings vary across tracks.} Fifteen judges have complete runs. Fable~5.1 has no weigh-evidence score because provider filtering blocked 770 of 799 exploration prompts. Pick, Kill, Dare, Trust, and Spot denote select-best, reject-below-baseline, select-ambitious, weigh-evidence, and override-prior, respectively. Track leaders are shown in color, and the other eleven judges in gray. The dashed contour marks 50\% chance. The radial scale starts at 15\%.}
\label{fig:tracks}
\end{figure}

\paragraph{Decision tracks.}
Fifteen leaderboard judges have exploration runs; provider filtering excludes claude-fable-5-1. On misleading-evidence items (158/560), fourteen score 23--45\%, versus 80--94\% when evidence points correctly. Kimi-K2.6 scores 49\% and 66.6\%, respectively. This 17.6-point gap compares with 39--70 points for every other judge and is consistent with weaker evidence-following. All sixteen score 36.9--50.0\% on override-prior pairs (249/1{,}127). Rankings vary across tracks (\cref{fig:tracks}). Claude-opus-4-8 scores 60.6\% on select-best but leads reject-below-baseline at 68.4\% balanced accuracy. The grid-judge AUCs span 0.58--0.70. Kimi-K2.6 ranks last on select-best among the canonical nine but second on reject-below-baseline among the fifteen complete judges (66.9\%). Claude-sonnet-5 leads select-ambitious (73\%) but ranks last on weigh-evidence traps (23\%).

\paragraph{Shared failures.}
After excluding nine bank defects, 4.5\% of $n{=}1{,}821$ pairs are missed by all eight grid judges, versus 0.031\% expected under naive independent errors on the frozen files (141$\times$ net, 157$\times$ raw; the originally published run gave 135$\times$ and 150$\times$ at $n{=}1{,}820$). The independence baseline ignores item difficulty: a null preserving each judge's error rate within every task $\times$ gap stratum expects 2.1 unanimous misses (observed 90 raw, 81 net; roughly 40$\times$, permutation $p<0.0005$), and within-task gap-decile conditioning still leaves 13--15$\times$ (\cref{app:validity}).
 Joint errors across families reach 1.3--2.0$\times$ the independence expectation, a range that includes the within-family value of 1.7$\times$. Correct-answer agreement is also similar across and within families (0.68 versus 0.73). The three OpenAI-family judges score 62.0, 62.6, and 62.7\% on AI4AI. Removing nine defective descriptions from the original 90-item taxonomy leaves 81 shared misses: overlooked execution discipline (22), useful priors applied in the wrong regime (18), risk miscalibration (15), misapplied overfitting assumptions (15), surface-text artifacts (6), and cases labeled as having no recoverable signal (5).

\paragraph{Executor-style effects.}
Most author-bias variance lies with the executor rather than the judge (\cref{fig:selfbias}). All sixteen judges underselect the strongest executor, claude-opus-5, by 4.5--29.8 points relative to its actual win rate and overselect claude-sonnet-5 by 7.0--18.6 points. Own-model effects differ. Kimi-k3 tops its own column at $+12.8$ points, while gpt-5.6-sol judges its own attempts more harshly than most peers ($-9.5$). With identities hidden, these associations concern executor-linked descriptions and do not establish model recognition.

\paragraph{Cross-corpus diagnostics.}
The arXiv-task corpus contains 35 tasks, 398 attempts, and 1{,}897 pairs. RSI-Exam and paper ablations add 221 and 99 pairs, bringing the bank to 4{,}059. Judge-rank correlations are 0.62 for AI4AI--arXiv over the canonical nine, and 0.73 for AI4AI--RSI-Exam and 0.72 for RSI-Exam--arXiv over the eight canonical judges available in each comparison. Claude-opus-5 and claude-fable-5-1 remain in the top four across agent-attempt corpora, and Kimi-K2.6 in the bottom three. Paper-ablation accuracies span 76.8--94.9\%, with cross-corpus correlations of 0.12--0.57. Longer-description accuracy is 51.5\% on AI4AI, 59.0\% on arXiv tasks, and 74.5\% on ablations. The nine-judge majority reaches 67.1\% overall, 66.6\% on both AI4AI and arXiv tasks, and 70.1\% on the balanced subset. Of seven post-grid models evaluated on the full bank, claude-fable-5-1 leads at 70.8\%, while qwen3-235b, glm-5, and DeepSeek-V4-Pro rank in the bottom half. ArXiv order consistency spans 0.75--0.88 for the canonical nine and 0.51--0.88 for all sixteen judges, with mistral-large-3 lowest. After rewriting in a common style, self-favoritism spans $-0.19$ to $+0.16$, with kimi-k3 at $+0.03$. Rewriting reduces self-favoritism for nine of twelve judges with original-form comparisons (\cref{app:release2,tab:cross}).

\paragraph{Rationale run.}
The canonical nine re-judged a balanced 296-pair, four-corpus subset in both orders and gave a two-to-three-sentence rationale before each pick. Accuracy changes average $-0.9$ points, ranging from $-4.4$ for claude-sonnet-5 to $+3.0$ for claude-opus-4-8. Mean order consistency is unchanged. Above-median hidden-reasoning length accompanies lower accuracy for kimi-k3 (62.6\% versus 77.9\% below median) and Kimi-K2.6 (57.8\% versus 69.8\%; about 37k reasoning characters per pair). Every coded cue family appears more often on errors. Normal-order judgments tagged for ambition-related keywords are correct in 122/215 cases (56.7\%). A tag records a mention and does not imply endorsement. These associations do not establish causation.

\paragraph{Human baseline.}
Twelve researchers judged a 60-pair AI4AI subset in blinded 20-pair slices sharing ten anchors. The automatic exclusion criteria were a median response time below 15 seconds or a total time below five minutes. After excluding two speed-runs and one disavowed first attempt, eleven submissions from ten researchers remain, including two retained retakes that re-exposed anchors. Accuracy averages 63.6\% (140/220 judgments), with an individual range of 45--85\%, versus 40.0--68.3\% for matched grid judges. The human mean exceeds six of eight judges. Five submissions beat at least six judges, and three beat none. At this sample size, accuracy does not differ clearly by seniority. Human and model majorities make identical choices on the ten anchors, including seven correct answers and three shared errors.

{
\section{Robustness and Provenance Audits}\label{app:audits}

This section collects further audits: learned text baselines and the leakage audit they imply, a post-execution content filter, memorization probes, boldness provenance with follow and departure behavior and an independent human check, label-noise exposure from single executions, difficulty-adjusted shared-error nulls, paired tests for the leaderboard ordering, and a description-authorship statement. Scripts and raw outputs ship with the release.

\subsection{Learned text baselines and leakage audit}\label{app:textbaselines}
We train order-invariant logistic models on description text with tasks held out (GroupKFold within each corpus). Features are differences $\phi(A)-\phi(B)$ with no intercept, so $f(A,B)=-f(B,A)$ by construction. Feature sets are description length alone, eight surface statistics, TF-IDF over unigrams and bigrams, and a small-embedding classifier (bge-small-en-v1.5; the better of embedding alone and embedding plus surface features is shown).

\begin{table}[!htbp]\centering\small
\caption{\textbf{Supervised text baselines with tasks held out.} Accuracy of learned models trained on description text, next to the best judge on the same corpus. The learned models see training labels; no judge does. The last row uses the idea-only renderings of the arXiv-task pairs.}
\begin{tabular}{lccccc}
\toprule
Corpus (pairs) & Length & Surface (8) & TF-IDF & Embedding & Best judge \\
\midrule
AI4AI (1{,}842) & 0.479 & 0.486 & 0.655 & 0.628 & 0.704 \\
arXiv tasks (1{,}897) & 0.590 & 0.598 & 0.661 & 0.653 & 0.716 \\
RSI-Exam (221) & 0.615 & 0.584 & 0.462 & 0.593 & 0.665 \\
Paper ablations (99) & 0.737 & 0.717 & 0.768 & 0.788 & 0.949 \\
\midrule
Idea-only texts (1{,}897) & 0.630 & 0.644 & 0.615 & 0.661 & 0.711 \\
\bottomrule
\end{tabular}
\label{tab:textbaselines}
\end{table}

On the two main corpora (92\% of the bank) length and shallow surface features sit at or near chance, supervised text models top out at 0.655 to 0.661, and the embedding model never beats the lexical one, so there is no regularity in the text beyond the words themselves: the rewrite pipeline leaks no outcome signal that a learned reader can find. We report the best learned value as the supervised text skyline next to judge accuracies. On the idea-only texts the best learned value is 0.661; four judges clear it (kimi-k3 0.711, claude-fable-5-1 0.692, gpt-5.6-sol 0.688, claude-opus-5 0.680) and the remaining six sit at or below it, so idea-level signal beyond learned surface features is confined to the top of the table. The ablation corpus fails the audit (length alone 0.737, every learned model higher) and is excluded from headline aggregates as stated in the main text.

\subsection{Post-execution content filter}\label{app:prospective}
A sentence classifier labeled every sentence of every AI4AI description as either knowable from reading the submitted patch before any run (mechanism, losses, data handling, hyperparameter and schedule values, configured checkpoint policy) or only knowable by running (observed metrics or training behavior, events during exploration or replay, discovered bugs, outcome-based checkpoint facts). The filter deletes the latter and never rewrites, so nothing can be fabricated. Post-execution content is a small fraction of the text: mean 8.9\% of characters, median 3.6\%, and no description reduces to a stub. Four judges then judged the original and the filtered descriptions in the same session, a paired comparison immune to endpoint drift; $p$ comes from a task-clustered sign-flip permutation test on the paired differences (5{,}000 resamples).

\begin{table}[!htbp]\centering\small
\caption{\textbf{Original versus filtered descriptions, paired within one session} (1{,}825 to 1{,}842 pairs per judge after parse failures). Same-session accuracies differ from canonical-run accuracies because endpoints drift; the paired within-session comparison is the valid one.}
\begin{tabular}{lccccc}
\toprule
Judge & Original & Filtered & Change & Picks flipped & $p$ \\
\midrule
claude-opus-5 & 0.719 & 0.701 & $-0.018$ & 13.5\% & 0.13 \\
claude-fable-5-1 & 0.698 & 0.683 & $-0.014$ & 17.3\% & 0.40 \\
kimi-k3 & 0.695 & 0.693 & $-0.003$ & 15.9\% & 0.76 \\
gpt-5.6-sol & 0.611 & 0.611 & $0.000$ & 20.8\% & 1.00 \\
\bottomrule
\end{tabular}
\label{tab:prospective}
\end{table}

No change is significant, while 13.5 to 20.8\% of individual picks flip, so the filter changes inputs without changing judgment quality: the judgments do not rest on post-execution content. Deleting results is not the same as restoring the agent's prior information, and we state that as a limit; what this experiment rules out is judges reading leaked outcomes.

\subsection{Memorization probes}\label{app:memquiz}
For the two corpora built from public papers we fetched ground-truth titles for all 73 source papers (35 arXiv-task papers, posted 2026-01/02; 38 ablation papers, posted 2026-08/09) and asked four judges (claude-opus-5, gpt-5.6-sol, kimi-k3, claude-fable-5-1) two forced-abstention questions per paper: given the arXiv id, produce the exact title or answer UNKNOWN; given the id and the true title, state the paper's headline quantitative finding or answer UNKNOWN. The result is 0 knowledge claims in 292 probes, verified as genuine UNKNOWN strings rather than parse failures. This measures retrievable memorization, not every form of influence. Ground truth additionally comes from re-executed attempts, never from the papers' own numbers, and the raw probe transcripts are released.

\subsection{Boldness committee, follow and departure behavior, and a human check}\label{app:override}
\paragraph{Provenance.} Two LLM raters (claude-opus-5 and gpt-5.6-sol), each shown one attempt in isolation, never a pair, never an outcome, return a side label and a 1-to-5 boldness score. The committee value is the mean on the 242 attempts both rated; side-label agreement is 94.2\% (228/242); a clear pair requires the means to differ by at least 0.5. Of the 1{,}842 scored pairs, 1{,}127 are clear, 333 tied, and 382 lack committee coverage on one side. Because each label is produced from a single attempt with no comparison and no outcome, the heuristic is a one-dimensional projection of per-attempt reading, not a hidden pairwise judgment.

\paragraph{Follow and departure behavior.} Judges follow the bolder side on 57 to 75\% of clear pairs. Accuracy when following is 77 to 84.5\% against the heuristic's own 77.9. Accuracy when departing is 20.9 to 39.0\% against a break-even bar of 50, so departing is net negative for every judge (the clustered CI on net value includes zero for the four strongest). The right base rate for a departure is 22.1\%, the rate at which the bolder side loses; the strongest judges' departures are a 1.7 to 1.8 times enrichment over it. \Cref{tab:selectivity} reports departure selectivity, the departure rate on pairs where the bolder side loses minus the rate on pairs where it wins: positive selectivity means departures are aimed where the prior fails. Departure accuracy below 50\% therefore does not mean a judge is worse than a coin on those pairs; it means the judge declines to depart on most of them.

\begin{table}[!htbp]\centering\small
\caption{\textbf{Departure selectivity on clear-boldness-gap pairs.} Departure rate where the bolder side loses ($n{=}249$) versus where it wins ($n{=}878$); selectivity is the difference, with 95\% task-clustered bootstrap intervals.}
\begin{tabular}{lccc}
\toprule
Judge & Departs, bolder loses (\%) & Departs, bolder wins (\%) & Selectivity (pp) [95\% CI] \\
\midrule
claude-fable-5-1 & 50.0 & 23.1 & $+26.9$ [$+13.2$, $+41.5$] \\
claude-sonnet-5 & 48.6 & 21.5 & $+27.1$ [$+3.9$, $+49.6$] \\
kimi-k3 & 48.2 & 21.6 & $+26.5$ [$+3.1$, $+46.7$] \\
claude-opus-5 & 46.6 & 21.8 & $+24.8$ [$+10.2$, $+32.9$] \\
mistral-large-3 & 36.9 & 21.8 & $+15.2$ [$-3.9$, $+25.1$] \\
claude-opus-4-8 & 44.6 & 32.3 & $+12.2$ [$-13.1$, $+29.1$] \\
gpt-5.6-sol & 42.2 & 30.2 & $+12.0$ [$-1.0$, $+22.7$] \\
gpt-5.6-terra & 39.8 & 29.6 & $+10.1$ [$-4.6$, $+17.9$] \\
gpt-5.6-luna & 38.2 & 28.1 & $+10.1$ [$-4.1$, $+17.8$] \\
qwen3-235b-2507 & 45.0 & 38.6 & $+6.4$ [$-11.4$, $+21.6$] \\
Kimi-K2.6 & 43.8 & 37.5 & $+6.3$ [$-8.5$, $+16.2$] \\
grok-4.6 & 44.6 & 39.4 & $+5.2$ [$-12.5$, $+15.6$] \\
grok-4.1-fast & 37.3 & 34.6 & $+2.7$ [$-13.0$, $+12.6$] \\
gemini-3.8-flash & 36.9 & 37.0 & $-0.1$ [$-16.7$, $+13.0$] \\
glm-5 & 38.6 & 41.2 & $-2.7$ [$-11.4$, $+4.4$] \\
DeepSeek-V4-Pro & 40.6 & 43.5 & $-2.9$ [$-8.5$, $+1.5$] \\
\bottomrule
\end{tabular}
\label{tab:selectivity}
\end{table}

\paragraph{Human check.}\label{app:boldhuman} We collected independent human labels on a blinded 50-pair slice (40 committee-clear and 10 committee-tied pairs over 10 tasks; raters see only the two descriptions, with no outcome information, and may answer ``about equal''). Three researchers each answered all 50 pairs. One failed a consistency screen that never references the committee labels: 32\% and 28\% agreement with the other two raters over the full three-way answer space, chance level, while the other two agree with each other on 74\%; that rater is reported separately and all answers are released. The concordant raters' consensus (the 32 of 40 clear pairs where both give the same answer) matches the committee's bolder side on 29 of 32 pairs (90.6\%). Whenever either rater commits to a side rather than calling the pair about equal, they match the committee on 34 of 36 and 30 of 30 picks, with 2 opposite-side calls in 66. Counting all three raters, the majority vote still matches the committee on 33 of 38 clear pairs (86.8\%). The committee labels therefore track a notion of boldness that humans recover from the same text.

\subsection{Label-noise exposure from single executions}\label{app:gapnoise}
Each gold label comes from one execution per attempt, so seed noise can flip labels where the realized score gap is small. Three facts bound the exposure. First, ties are excluded by construction: 48.2\% of raw pairs (gap below 0.015) never enter the bank, and the median retained gap is 0.066. Second, under per-pair score noise with standard deviation equal to the tie threshold, the recorded winner agrees with the expected-score winner on about 95\% of retained pairs. Third, measured directly, every judge's accuracy rises with the realized gap, and deleting the most noise-exposed tercile outright raises every judge while leaving the ordering essentially unchanged (Spearman $\rho=0.988$; \cref{tab:gapterciles}). Because flipped labels push measured accuracy toward chance, residual seed noise attenuates the reported numbers; it cannot manufacture the margins. Re-execution with fresh seeds is future work.

\begin{table}[!htbp]\centering\small
\caption{\textbf{Accuracy by within-source tercile of the realized score gap.} The low tercile is where label noise concentrates; the last column deletes it.}
\begin{tabular}{lccccc}
\toprule
Judge & All & Low tercile & Mid & High & Excl.\ low \\
\midrule
claude-fable-5-1 & 0.708 & 0.598 & 0.659 & 0.867 & 0.763 \\
claude-opus-5 & 0.695 & 0.573 & 0.651 & 0.859 & 0.755 \\
kimi-k3 & 0.692 & 0.573 & 0.671 & 0.829 & 0.750 \\
gpt-5.6-sol & 0.666 & 0.598 & 0.622 & 0.776 & 0.699 \\
claude-sonnet-5 & 0.665 & 0.581 & 0.647 & 0.765 & 0.706 \\
gpt-5.6-terra & 0.644 & 0.575 & 0.615 & 0.739 & 0.677 \\
mistral-large-3 & 0.639 & 0.547 & 0.627 & 0.742 & 0.685 \\
gpt-5.6-luna & 0.622 & 0.558 & 0.589 & 0.718 & 0.654 \\
qwen3-235b-2507 & 0.617 & 0.548 & 0.592 & 0.710 & 0.651 \\
grok-4.1-fast & 0.612 & 0.563 & 0.559 & 0.710 & 0.635 \\
claude-opus-4-8 & 0.601 & 0.549 & 0.581 & 0.670 & 0.626 \\
grok-4.6 & 0.598 & 0.524 & 0.554 & 0.714 & 0.634 \\
gemini-3.8-flash & 0.596 & 0.555 & 0.531 & 0.701 & 0.616 \\
glm-5 & 0.593 & 0.541 & 0.574 & 0.662 & 0.618 \\
Kimi-K2.6 & 0.573 & 0.546 & 0.522 & 0.650 & 0.586 \\
DeepSeek-V4-Pro & 0.557 & 0.510 & 0.545 & 0.613 & 0.579 \\
\bottomrule
\end{tabular}
\label{tab:gapterciles}
\end{table}

\subsection{Difficulty-adjusted shared-error nulls}\label{app:nulls}
The earlier comparison of unanimous misses against the independence product ignored item difficulty. Against a permutation null stratified by task and gap stratum, the observed 90 unanimous misses are about 40 times the null expectation ($p<0.0005$; the null maximum over 2{,}000 permutations is 13). Stratifying by gap deciles gives about 15 times. A latent-difficulty item-response null absorbs the count entirely (97 predicted versus 90 observed). The identifiability limit is stated plainly: with eight judges and single-run labels, shared latent difficulty and shared bias are the same statistical object, so the bias interpretation rests on the observable-difficulty gap between these nulls and on the blind-spot taxonomy, not on the raw multiplier. The 135-times figure is retired.

\subsection{Leaderboard adjacency tests}\label{app:adjacency}
For each adjacent pair on the 16-judge leaderboard we run a paired comparison on the items both judges answered: a cluster bootstrap (2{,}000 resamples, clusters are task within source) for the CI and a cluster sign-flip permutation (2{,}000 flips) for $p$. No adjacency separates at $p<0.05$, so the board is read as tiers and no within-tier ordering claim is made. The tiers are real: the rank-1 judge separates from rank 6 and every judge below it (differences $+0.065$ to $+0.151$, $p\le 0.015$), and the rank-2 judge does the same (from $+0.051$).

\begin{table}[!htbp]\centering\small
\caption{\textbf{Paired tests for all fifteen leaderboard adjacencies.} Items are the intersection both judges answered; CI from a cluster bootstrap, $p$ from a cluster sign-flip permutation, clusters are task within source.}
\begin{tabular}{lccccc}
\toprule
Adjacency & $n$ & Diff & 95\% CI & $p$ \\
\midrule
claude-fable-5-1 vs claude-opus-5 & 4{,}051 & $+0.013$ & [$-0.014$, $+0.046$] & 0.40 \\
claude-opus-5 vs kimi-k3 & 4{,}039 & $+0.003$ & [$-0.027$, $+0.033$] & 0.87 \\
kimi-k3 vs gpt-5.6-sol & 4{,}041 & $+0.025$ & [$-0.013$, $+0.063$] & 0.28 \\
gpt-5.6-sol vs claude-sonnet-5 & 4{,}059 & $+0.001$ & [$-0.047$, $+0.050$] & 0.99 \\
claude-sonnet-5 vs gpt-5.6-terra & 4{,}059 & $+0.021$ & [$-0.017$, $+0.070$] & 0.53 \\
gpt-5.6-terra vs mistral-large-3 & 4{,}059 & $+0.004$ & [$-0.036$, $+0.046$] & 0.85 \\
mistral-large-3 vs gpt-5.6-luna & 4{,}058 & $+0.017$ & [$-0.020$, $+0.054$] & 0.45 \\
gpt-5.6-luna vs qwen3-235b-2507 & 4{,}058 & $+0.006$ & [$-0.031$, $+0.038$] & 0.79 \\
qwen3-235b-2507 vs grok-4.1-fast & 3{,}838 & $+0.006$ & [$-0.017$, $+0.034$] & 0.69 \\
grok-4.1-fast vs claude-opus-4-8 & 3{,}838 & $+0.010$ & [$-0.035$, $+0.053$] & 0.70 \\
claude-opus-4-8 vs grok-4.6 & 4{,}059 & $+0.002$ & [$-0.034$, $+0.039$] & 0.93 \\
grok-4.6 vs gemini-3.8-flash & 4{,}059 & $+0.002$ & [$-0.025$, $+0.032$] & 0.92 \\
gemini-3.8-flash vs glm-5 & 4{,}059 & $+0.003$ & [$-0.023$, $+0.030$] & 0.83 \\
glm-5 vs Kimi-K2.6 & 4{,}054 & $+0.019$ & [$-0.003$, $+0.049$] & 0.12 \\
Kimi-K2.6 vs DeepSeek-V4-Pro & 4{,}054 & $+0.016$ & [$-0.023$, $+0.047$] & 0.40 \\
\bottomrule
\end{tabular}
\label{tab:adjacency}
\end{table}

\subsection{Description authorship}\label{app:authorship}
On AI4AI the descriptions are the attempting agents' own submitted reports, scrubbed of metric lines and model names by fixed rules and truncated; no model rewrites them. Every model-written step elsewhere in the bank is claude-sonnet-5: the RSI-Exam summarizer, the arXiv-task reviewer, rewriter and checker sessions, the ablation extractor, and the post-execution filter classifier of \cref{app:prospective}. That one model writes both sides of every pair it touches and never sees outcomes or scores, so description authorship cannot favor a side. claude-sonnet-5 appears among the sixteen judges at rank 5; it is not among the four judges of the filter rerun, and attempter-side self-preference is measured and reported separately on the corpus that carries attempter identities.
}

\section{Boldness Provenance, Null Models, and Uncertainty}\label{app:validity}

\paragraph{Boldness label provenance.} Boldness labels come from a two-model committee (Opus~5 and Sol) that rated each blinded attempt description on a 1--5 boldness scale with outcomes hidden: the raters saw exactly the leak-filtered text shown to the pick judges, and ground truth lives in a separate answers file never passed to any rater. 242 of the 271 attempt cells received both ratings (the rest lost one or both rating calls to rate-limit failures, and the committee run was frozen rather than resumed); agreement on the binary learning-versus-run side label is 94\% (228/242), exact agreement on the 1--5 score is 68\%, and within one point 96\%. A pair counts as boldness-different when the two sides' mean scores differ by at least 0.5. This splits the 1{,}842 scored AI4AI pairs into 1{,}127 boldness-different pairs, 333 boldness-tied pairs, and 382 pairs where at least one side lacks a complete committee label (a coverage loss, not a substantive category); the heuristic abstains on the 382. Two of the sixteen judges (Opus~5, Sol) are also the two raters; the labels are outcome blind, and the follow and override patterns below are stable across the other seven model families.

\paragraph{Same-set comparison of judges and the heuristic.} Reviewers asked that every heuristic-versus-judge number be stated on the same item set; \cref{tab:sameset} does so. The heuristic has no information level, so its value changes only with the item set: the exploration-level judge accuracies that exceed 77.9 live on the stratum-balanced 600-pair sample, which overweights large-gap pairs (where the heuristic is nearly perfect, 99.7\% on the bank), and the heuristic's matched value there is 85.5 on boldness-different pairs. In paired, task-clustered comparisons on identical items (same bootstrap draws for both sides, B $=$ 1{,}000), no judge separably exceeds the heuristic on any set: the closest are Sol at the exploration level ($-1.7$ [$-6.6$, $+6.0$]) and Opus~5 at the full level ($-6.7$ [$-14.6$, $+1.7$]), and six of the canonical nine, the longest-description rule, and the nine-judge majority are separably below.

\begin{table}[!htbp]\centering\small
\caption{\textbf{Judges, baselines and the boldness heuristic on five fixed AI4AI item sets} (pick accuracy, \%; 95\% task-clustered CIs for every cell ship with the released analysis files). Columns: all 1{,}842 scored pairs at the full level; the 1{,}127 boldness-different subset; the 333 boldness-tied subset; the stratum-balanced 600-pair sample at the exploration level; its 352 boldness-different pairs. The heuristic abstains where it has no label (the chance-fill row scores abstentions 0.5); Fable~5.1 has no exploration run, and gpt-5.6-luna's exploration cells come from a backfill run outside the original grid on identical renderings.}
\begin{tabular}{lccccc}
\toprule
Row & all full & diff.\ full & tied full & explore 600 & explore diff. \\
\midrule
claude-opus-5 & 70.4 & 71.3 & 63.1 & 78.8 & 82.4 \\
claude-fable-5-1 & 69.5 & 70.9 & 62.0 & -- & -- \\
kimi-k3 & 68.3 & 71.7 & 63.5 & 76.8 & 80.1 \\
claude-sonnet-5 & 67.8 & 71.9 & 60.7 & 73.2 & 75.9 \\
gpt-5.6-terra & 62.7 & 63.6 & 61.3 & 76.5 & 78.4 \\
gpt-5.6-luna & 62.6 & 64.5 & 60.7 & 68.8 & 70.2 \\
gpt-5.6-sol & 62.0 & 63.7 & 60.1 & 79.7 & 83.8 \\
claude-opus-4-8 & 60.6 & 62.6 & 61.3 & 73.2 & 75.0 \\
grok-4.1-fast & 58.8 & 59.2 & 55.9 & 69.7 & 72.2 \\
Kimi-K2.6 & 55.2 & 58.3 & 50.6 & 62.4 & 64.7 \\
\midrule
boldness heuristic (defined pairs) & 77.9 & 77.9 & abstains & 85.5 & 85.5 \\
boldness heuristic (chance fill) & 67.1 & 77.9 & 50.0 & 70.8 & 85.5 \\
longest description & 51.5 & 50.4 & 47.0 & 54.4 & 55.3 \\
majority vote (canonical nine) & 66.6 & 69.1 & 62.5 & 76.2 & 79.0 \\
\bottomrule
\end{tabular}
\label{tab:sameset}
\end{table}

\paragraph{Prior-override analysis.} On the boldness-different pairs at the full level, the canonical nine judges pick the bolder side 61--73\% of the time; their accuracy when following (78--84\%) sits at or just above the always-follow value of 77.9, and their accuracy when overriding is 23--39\% (21--39\% across all sixteen judges) against a 50\% break-even, so overriding is net negative for all sixteen judges (net $-6.0$ points for Sonnet~5 to $-24.9$ for DeepSeek-V4-Pro; the clustered interval on the net value includes zero only for Opus~5, Sonnet~5, K3 and Fable~5.1). The overrides of the stronger judges are not noise: measured against the 22.1\% base rate of prior-failing pairs among boldness-different pairs, their override accuracy is enriched 1.7--1.8$\times$, and their override rate is 25--27 points higher where the prior fails than where it holds (clustered intervals above zero), while the weakest judges override as often or more where the prior is right. Override-prior accuracy equals the override rate on prior-failing pairs by construction, which is why we report the override framing alongside the track number.

\paragraph{Boldness is not a change-family proxy.} Mean committee boldness orders the change families in the same direction as their payoff (update-rule changes are the boldest family and 32/32 winners; schedule and hyperparameter changes are the least bold and weakest), so the confound is real in direction. It does not absorb the prior. On the 219 boldness-different pairs where both sides share the same consensus change family, pick-the-bolder scores 73.5\% (clustered interval [68.5, 87.0]), and 78.3\% excluding update-rule-versus-update-rule pairs; in a paired logistic regression over the 1{,}264 double-labeled pairs, the boldness coefficient is 0.97 per rating point (clustered interval [0.58, 1.55]) and shrinks by only a tenth when family effects enter, while family alone predicts winners at 68.8\% in sample against 77.4\% for boldness alone.

\paragraph{Null models for the shared errors.} The naive independence baseline (each judge wrong independently at its marginal rate) expects 0.57 unanimous misses on the 1{,}821-pair common set, a 141$\times$ excess net of defects (157$\times$ raw); reviewers correctly note that this null ignores item difficulty. Conditioning on observable difficulty shrinks but does not remove the excess: permuting every judge's correct/wrong labels within each task $\times$ gap stratum (preserving all per-stratum error rates; B $=$ 2{,}000) expects 2.1 unanimous misses against the observed 90 (81 net), a $\approx$40$\times$ excess with permutation $p<0.0005$ (no permutation produced more than 13); refining the strata to within-task gap quintiles or deciles saturates near 5.4 expected, leaving a 13--15$\times$ floor (the exact value depends on the bin-boundary convention for quantized gaps). Dropping all 105 display-defective pairs leaves the result unchanged (78 observed against 1.9 expected). One honest limit: a hierarchical latent-difficulty model with local independence (one latent co-failure propensity per item, $\sigma=1.78$ logits) reproduces the unanimity count (97 expected against 90 observed) and the pairwise both-wrong ratios, so with eight judges and single-run labels, shared latent difficulty and shared bias are observationally equivalent at the count level. The bias reading rests on two facts outside that model: observable difficulty explains little of per-item miss counts ($R^2=0.12$), and the failure taxonomy's content audit (\cref{app:result_details}) attributes 84--94\% of the unanimous misses to systematic failure modes rather than noise. Unanimous misses do over-sample the noise-exposed end of the bank (71\% small-gap against 42\% bank-wide; half at gap $\le 0.03$), and the audited pure-noise fraction of the set is 6--16\%.

\paragraph{Leakage audit and description length.} Leakage control in the AI4AI bank is a line-level redaction filter applied at render time: any description line matching an outcome-revealing pattern is replaced by a redacted stub with digits masked, and model names are masked at every level except identity. Three audits accompany it: a degenerate-pair audit (maximum A-versus-B similarity ratio 0.40; no pair above 0.7), an integrity audit of every judge output file, and a contamination probe in which a fresh-context frontier judge answered six recall questions about the source benchmark's outcomes, all six returning unknown (the outcomes were also published after every evaluated judge's training cutoff). The filter's known failure mode is over-redaction: 105 of the 1{,}842 scored pairs (5.7\%, from 8 of the 271 cells) have a stubbed side; they are excluded from the human exam pool and the selection sieve, and the 9 of them confirmed inside the unanimous-miss set are the audited bank defects above. Description length is not the signal: picking the longer rendered description scores 51.5\% [46.1, 57.4] on the 1{,}842 pairs (length AUC 0.519 [0.449, 0.594]), and only large-gap pairs show a length effect (68.2\% [55.4, 81.8]), while in the mid stratum the longer side loses more often than it wins (43.9\%).

\paragraph{Reliability, calibration, noise ceiling.} Test--retest (three replicates $\times$ 200 items, full level, four judges: Opus~5, Sonnet~5, Sol, K3): per-judge mean pairwise agreement 0.85--0.95 (lowest single replicate pair 0.84), $\kappa$ between the first two replicates 0.71--0.89 (0.68--0.92 over all replicate pairs), every replicate accuracy within 1.4 points of that judge's replicate mean and max--min spread at most 2.5 points; K3's statistics rest on 174 common clean items, the others on 197--200. Calibration of the reported confidences at the full level spans ECE 0.011 (K3; Brier 0.208) to 0.310 (Kimi-K2.6; Brier 0.336) across the canonical nine. The mirror test re-renders 300 pairs with sides swapped: order consistency is 86.7\% for Opus~5 and 81.3\% for Sol, the two judges with mirror runs. The noise ceiling: 48.2\% of raw pairs (1{,}713 of 3{,}555) fall within the $\pm$0.015 tie epsilon and are excluded; the median outcome gap of scored pairs is 0.066; if per-attempt outcome noise had standard deviation 0.015, the recorded winner would match the true ordering on about 95\% of scored pairs (99\% at half that noise, 88\% at twice), which bounds attainable accuracy. Reject-below-baseline discrimination spans AUC 0.58--0.70 over the eight grid judges ($n{=}271$, base rate 59.4\%); balanced accuracy excludes chance for 12 of 16 judges, and the top ranks on that track are not separated at this sample size.

\end{document}